\documentclass[letterpaper]{article}
\usepackage{aaai2027}
\usepackage[hyphens]{url}
\usepackage{graphicx}
\usepackage{natbib}
\usepackage{caption}
\usepackage[ruled,vlined]{algorithm2e}
\usepackage{amsmath}
\usepackage{amssymb}
\usepackage{amsthm}
\usepackage{booktabs}
\usepackage{tikz}
\usetikzlibrary{arrows.meta}
\newtheorem{theorem}{Theorem}[section]

\newtheorem{proposition}[theorem]{Proposition}

\theoremstyle{definition}
\newtheorem{definition}[theorem]{Definition}
\theoremstyle{plain}

\DeclareMathOperator*{\argmin}{arg\,min}
\newcommand{\xmark}{$\times$}

\newcommand{\Reg}{\mathrm{Reg}}
\newcommand{\CVaR}{\mathrm{CVaR}}
\newcommand{\VaR}{\mathrm{VaR}}

\newcommand{\E}{\mathbb{E}}
\newcommand{\R}{\mathbb{R}}
\newcommand{\Prob}{\mathbb{P}}
\newcommand{\lmu}{\underline{\mu}}
\newcommand{\lsig}{\underline{\sigma}}

\title{Online Learning of Reliable Shortest Paths: A Combinatorial Bandit Approach}
\author{
    Hins Hu\textsuperscript{\rm 1},
    Samitha Samaranayake\textsuperscript{\rm 1},
    Hongyi Jiang\textsuperscript{\rm 2}\corresponding
}
\affiliations{
    \textsuperscript{\rm 1}Cornell University\\
    \textsuperscript{\rm 2}City University of Hong Kong\\
    zh223@cornell.edu, samitha@cornell.edu, hongyi.jiang@cityu.edu.hk
}

\begin{document}

\maketitle

\begin{abstract}
Multi-armed bandit (MAB) algorithms have been widely adopted for solving combinatorial optimization problems with unknown parameters in an online manner, including the classical shortest path problem. However, many real-world applications, such as transportation navigation, packet routing, and supply chain logistics, require not only minimizing the expected path cost but also accounting for variability in edge costs to ensure reliable performance. In this paper, we study the \emph{online learning of reliable shortest paths} under a risk-aware objective that linearly combines the path mean and standard deviation (M-SD). We show that M-SD is a principled surrogate for Conditional Value-at-Risk (CVaR), exactly under Gaussian path costs and as a distribution-free upper bound in general. We characterize the \emph{reliability gap} between nominal and reliable routing in terms of the non-diversifiable share of path variance. We propose a Lower Confidence Bound (LCB) algorithm, called \textsc{Reliable-LCB}, with a provable regret bound of $\widetilde{\mathcal{O}}\big((1+\lambda)\sqrt{m\,L\,T}\big)$, where $m$ is the number of edges, $L$ is the maximum path length, $T$ is the number of learning rounds, and $\lambda > 0$ is the risk-aversion parameter. The algorithm further extends to known non-negative correlations among edge costs. Experiments on risk-concentrated synthetic instances demonstrate that \textsc{Reliable-LCB} consistently identifies paths with markedly lower CVaR than nominal bandit algorithms that ignore variability.
\end{abstract}

\section{Introduction}
\label{sec:intro}

The shortest path problem is one of the most fundamental problems in combinatorial optimization, with applications spanning transportation networks \citep{bast2016route}, communication systems \citep{moy1998ospf}, logistics \citep{toth2014vehicle}, and robotics \citep{lavalle2006planning}. Given a directed graph $G = (V, E)$ with edge costs, the goal is to find a path from a source vertex to a sink vertex that minimizes the total cost. While classical algorithms such as Dijkstra's algorithm \citep{dijkstra1959note} efficiently solve this problem when edge costs are known and deterministic, many real-world scenarios involve \emph{uncertainty} in edge costs.

Two important extensions address this uncertainty: the \emph{Stochastic Shortest Path} (SSP) problem and the \emph{Online Shortest Path} (OSP) problem. In SSP, edge costs are random variables with known or partially known distributions, and the objective often involves expectations or risk measures \citep{sigal1980stochastic,polychronopoulos1996stochastic}. In OSP, the learner repeatedly selects paths and observes realized costs, learning to minimize cumulative regret over time \citep{gyorgy2007online}. These two perspectives share significant overlap, as stochasticity fundamentally drives the need for learning.

The \emph{Online Stochastic Shortest Path} (OSSP) problem, recently studied by \citet{lagos2025online}, combines both attributes: edge costs are drawn from unknown distributions, and the learner must balance exploration (gathering information about edge cost distributions) with exploitation (selecting paths believed to be optimal based on current estimates). This framework naturally fits within the \emph{Combinatorial Multi-Armed Bandit} (CMAB) paradigm \citep{chen2013combinatorial,combes2015combinatorial}, where each path corresponds to an ``arm'' composed of multiple ``base arms'' (i.e., edges). Our work builds upon the OSSP by integrating a risk-aware objective to account for reliable performance under uncertainty.

While the existing work on OSSP focuses on minimizing the expected path cost, many applications require \emph{reliability}, that is, paths should have not only low expected cost but also low variability. Consider a traveler who must arrive at the airport by a deadline: minimizing expected travel time is insufficient if the chosen route has high variance, potentially causing missed flights. Similarly, in packet routing, consistent latency may be more valuable than low average latency with occasional spikes.

Several risk-aware objectives have been proposed in the literature. The \emph{on-time arrival} objective \citep{fan2005arriving} maximizes the probability of arriving within a deadline. The \emph{mean-variance} (M-V) objective \citep{sen2001mean} minimizes $\E[C] + \eta \cdot \mathrm{Var}[C]$ for path cost $C$. The \emph{mean-standard-deviation} (M-SD) objective \citep{khani2015exact} minimizes
\begin{equation}
w(P) = \sum_{e \in P} \mu_e + \lambda \sqrt{\sum_{e \in P} \sigma_e^2},
\label{eq:msd}
\end{equation}
where $\mu_e$ and $\sigma_e$ are the mean and standard deviation of edge $e$'s cost, respectively, and the \emph{risk-aversion} parameter $\lambda > 0$ controls the trade-off between expected cost and variability.

M-SD is a practical choice of reliability objective because the mean and standard deviation share the same unit, so $\lambda$ is a safety margin measured in standard deviations. Furthermore, in Section~\ref{sec:characterization}, we characterize M-SD as a principled surrogate for the \emph{Conditional Value-at-Risk} (CVaR) \citep{rockafellar2000optimization}, a generic tail risk measure widely adopted in many areas such as actuarial science \citep{landsman2003tail}, finance \citep{artzner1999coherent}, and reliability engineering \citep{rockafellar2010buffered}.

However, M-SD is not a drop-in replacement for the expected cost, since the edge standard deviations are coupled in a path in a \emph{non-additive} manner, so that Bellman's principle no longer applies, and both $\mu_e$ and $\sigma_e$ must be learned from bandit feedback. No prior work learns such a path online: the reliable routing literature takes the edge distributions as given, while the OSSP optimizes the expected cost (Table~\ref{tab:comparison}).

\paragraph{Contributions.}
In this paper, we formulate the \emph{Reliable Online Stochastic Shortest Path} (Reliable-OSSP) problem, which combines the M-SD objective with the CMAB framework. Our main contributions are threefold:
\begin{enumerate}
    \item We characterize reliability from two angles, showing that M-SD is a principled surrogate for CVaR and that the gap between nominal and reliable optima is governed by the non-diversifiable share of path variance.
    \item We propose \textsc{Reliable-LCB}, a Lower Confidence Bound (LCB) algorithm, and prove sublinear regret bounds for it. The algorithm and its analysis both extend to \emph{known correlations} among edge costs.
    \item We validate the approach on risk-concentrated synthetic instances, where \textsc{Reliable-LCB} reaches a CVaR about 13\% below that of nominal bandit algorithms, and ignoring known correlations costs up to 10\% more.
\end{enumerate}
\begin{table}[t]
\centering
\caption{Related works on online or reliable shortest path}
\label{tab:comparison}
\setlength{\tabcolsep}{4pt}
\begin{tabular}{lccc}
\toprule
\textbf{Work} & \textbf{Objective} & \textbf{Online} & \textbf{Corr.} \\
\midrule
Sen et al. \citeyearpar{sen2001mean} & M-V & \xmark & \checkmark \\
Fan et al. \citeyearpar{fan2005arriving} & $\Prob(\text{on time})$ & \xmark & \xmark \\
Xing and Zhou \citeyearpar{xing2011finding} & M-SD & \xmark & \checkmark \\
Khani and Boyles \citeyearpar{khani2015exact} & M-SD & \xmark & \xmark \\
Lagos et al. \citeyearpar{lagos2025online} & Mean & \checkmark & \checkmark \\
\textbf{Our work} & \textbf{M-SD} & \checkmark & \checkmark \\
\bottomrule
\end{tabular}
\end{table}

\section{Related Work}

Our work connects several research threads. We provide a brief overview here and defer a detailed literature review to Appendix~A.

\paragraph{Online Stochastic Shortest Path.}
\citet{lagos2025online} study the OSSP problem under the expected cost objective, proposing Thompson Sampling algorithms that exploit spatial correlation between nearby arcs to learn faster, and evaluating them empirically. Our work extends this framework to a risk-aware objective.

\paragraph{Combinatorial Multi-Armed Bandits.}
The CMAB framework \citep{chen2013combinatorial,cesabianchi2012combinatorial,combes2015combinatorial} studies online learning with exponentially many arms that share structure. Our setting falls within this framework, with paths as super-arms and edges as base arms. However, the non-additive M-SD objective and the two unknown moments require novel analysis techniques.

\paragraph{Loop-Free OSSP.}
A related but distinct line of work studies OSSP from an MDP perspective \citep{neu2010online,neu2012adversarial,rosenberg2019online,rosenberg2020near}, where states correspond to nodes and transitions may be stochastic. \citet{bertsekas1991analysis} used the term SSP for this type of model with deterministic edge costs. In contrast, our formulation assumes deterministic graph topology with only edge costs being stochastic.

\paragraph{Reliable Shortest Path.}
The offline reliable shortest path problem has been studied under various objectives \citep{sen2001mean,fan2005arriving,xing2011finding,khani2015exact}. Our work is the first to combine the M-SD objective with online learning.

\color{black}

\section{Problem Formulation}
\label{sec:formulation}

We formalize the Reliable-OSSP problem in this section.

\paragraph{Graph Model.}
Let $G = (V, E)$ be a directed graph with $|E| = m$ edges, a source vertex $o \in V$, and a sink vertex $d \in V$. We consider only simple $o$-$d$ paths (no repeated vertices). Let $L = |V| - 1$ denote an upper bound on the number of edges in any simple path, and let $\mathcal{P}_{od}$ denote the set of all simple $o$-$d$ paths.

\paragraph{Stochastic Edge Costs.}
Each edge $e \in E$ carries a random cost $X_e$ supported on $[0, 1]$ with unknown mean $\mu_e$ and unknown variance $\sigma_e^2 \leq 1/4$. The joint distribution of the cost vector $(X_e)_{e \in E}$ is fixed throughout the horizon. Across edges, we consider two cases: \emph{independent} edge costs (spatial independence) and \emph{correlated} edge costs with a known correlation matrix, which is introduced later.

\paragraph{Online Learning.}
The learning proceeds over $T$ rounds. In each round $t = 1, \ldots, T$, a fresh copy of the cost vector is drawn, independently of all previous rounds, and:
\begin{enumerate}
    \item The learner selects a path $P_t \in \mathcal{P}_{od}$ based on past observations.
    \item The learner observes the realized costs $\{X_{e,t}\}_{e \in P_t}$, where $X_{e,t}$ denotes the round-$t$ realization of $X_e$.
    \item The learner updates estimates of edge parameters.
\end{enumerate}
Importantly, only edges in the selected path are observed, which is known as \emph{semi-bandit} feedback \citep{audibert2014regret}.

\paragraph{Risk-Aware Objective.}
The risk of path $P$ is the M-SD objective $w(P)$ as defined in \eqref{eq:msd}, in which the risk aversion $\lambda > 0$ is known to the learner.

\paragraph{The Correlated Case.}
When the spatial independence is dropped, a known correlation matrix $R \in \R^{m \times m}$ with non-negative entries $R_{ef} = \mathrm{corr}(X_e, X_f)$ is given. The only change to the objective is that the standard deviation term in \eqref{eq:msd} becomes the true path standard deviation,
\begin{equation}
w(P) = \sum_{e \in P} \mu_e + \lambda \, \|\sigma_P\|_{R_P}, \quad \|z\|_{R_P} \triangleq \sqrt{z^\top R_P z},
\label{eq:corr-risk}
\end{equation}
where $\sigma_P = (\sigma_e)_{e \in P}$ and $R_P$ is the principal submatrix of $R$ indexed by $P$. The complete treatment of the correlated case (model, algorithm, and analysis) is deferred to Appendix~E.

\paragraph{Pseudo Regret.}
Let $P^\star = \arg\min_{P \in \mathcal{P}_{od}} w(P)$ be the optimal path and $w^\star = w(P^\star)$ be the optimal risk. The cumulative \emph{pseudo-regret} over $T$ rounds is
\begin{equation}
\Reg(T) \triangleq \sum_{t=1}^{T} \big( w(P_t) - w^\star \big).
\label{eq:regret}
\end{equation}
Note that $P^*$ is unknown to the learner given that the underlying cost distribution is unknown.

\section{Characterization of Reliability}
\label{sec:characterization}
This section characterizes reliability in stochastic shortest paths from two perspectives. (1) It draws a theoretical bridge between M-SD and CVaR, justifying our use of M-SD as a surrogate for CVaR, the widely adopted generic risk measure motivated in Section~\ref{sec:intro}. (2) It characterizes the reliability gap between the nominal and the reliable optimal paths, which quantifies the potential benefit of reliable routing. All proofs for this section are in Appendix~B.

\subsection{M-SD as a CVaR Surrogate}
\label{subsec:surrogate}

Formally, CVaR at level $\alpha \in (0, 1)$ is the expected cost in the worst $\alpha$-fraction of outcomes:
\begin{equation}
\CVaR_\alpha(X) \triangleq \E\big[ X \mid X \geq \VaR_\alpha(X) \big],
\label{eq:cvar}
\end{equation}
where $X$ is the target random variable and $\VaR_\alpha(X)$ is the $(1-\alpha)$-quantile of $X$. M-SD is exactly CVaR when the path cost is Gaussian, as shown in Proposition~\ref{prop:gaussian}. At risk level $\alpha$, CVaR equals the mean plus a fixed multiple $k(\alpha)$ of the standard deviation. Moreover, the Gaussian assumption can be imposed at the edge level, because every path cost is Gaussian if the edge costs are jointly Gaussian with arbitrary correlations.
\begin{proposition}[M-SD = CVaR under Gaussianity]
\label{prop:gaussian}
Let $X \sim N(\mu, \sigma^2)$. Then
\begin{equation*}
\CVaR_\alpha(X) = \mu + k(\alpha)\,\sigma, \qquad k(\alpha) \triangleq \frac{\varphi\big(\Phi^{-1}(1-\alpha)\big)}{\alpha},
\end{equation*}
where $\varphi$ and $\Phi$ are the standard Gaussian density and distribution function. In particular, minimizing $\CVaR_\alpha$ is equivalent to minimizing M-SD with $\lambda = k(\alpha)$.
\end{proposition}

When the Gaussian assumption is relaxed, M-SD is no longer exactly CVaR, but it remains a useful upper bound for CVaR with a different risk-aversion parameter $\lambda$, as shown in Proposition~\ref{prop:sandwich}. The result is distribution-free, using only the first two moments. The upper bound is a CVaR counterpart of Cantelli's one-sided Chebyshev inequality. It follows from the variational formula of CVaR \citep{rockafellar2000optimization} combined with the moment bound of \citep{scarf1958min}.
\begin{proposition}[Distribution-free upper bound]
\label{prop:sandwich}
Let $X$ be a random variable with mean $\mu$ and variance $\sigma^2 < \infty$. Then
\begin{equation*}
\CVaR_\alpha(X) \;\leq\; \mu + c(\alpha)\,\sigma, \qquad c(\alpha) \triangleq \sqrt{\tfrac{1-\alpha}{\alpha}},
\end{equation*}
and the equality is attained by a two-point distribution. In particular, minimizing M-SD with $\lambda = c(\alpha)$ is equivalent to minimizing the worst-case $\CVaR_\alpha$ over all distributions with mean $\mu$ and variance $\sigma^2$.
\end{proposition}

The two propositions are endpoints of a spectrum. Since $k(\alpha) < c(\alpha)$ always holds (e.g., at $\alpha = 0.05$, $k(\alpha) \approx 2.06$ and $c(\alpha) = \sqrt{19} \approx 4.36$), sweeping $\lambda$ from $k(\alpha)$ to $c(\alpha)$ therefore interpolates from full trust in Gaussian tails to trust in nothing beyond the first two moments. In this sense, the $\lambda$ in M-SD is not an arbitrary knob but an encoding of one's belief about the upper tail of the path-cost distribution. Both propositions are assembled from classical ingredients in risk theory \citep{elghaoui2003worst}. We rephrase them to establish M-SD as a principled CVaR surrogate for online learning, rather than to claim novel probabilistic theorems.

\subsection{The Reliability Gap}
\label{subsec:gap}

Neighboring literatures quantify what risk awareness changes in shortest paths from three perspectives: computation for the reliable paths \citep{khani2015exact}, travelers' valuation of reduced variability \citep{zang2026reliability}, and equilibrium inefficiency \citep{lianeas2019risk}. None of them characterizes the condition when the nominal and the reliable optima deviate and the size of the resulting gap in the M-SD objective.

\begin{figure}[htbp!]
\centering
\resizebox{0.98\columnwidth}{!}{%
\begin{tikzpicture}[line cap=round, >={Stealth[length=2.2mm]}]
  \definecolor{riskred}{RGB}{178, 34, 34}
  \definecolor{relblue}{RGB}{34, 87, 122}
  \definecolor{cloudgray}{RGB}{178, 178, 178}
  \definecolor{isogray}{RGB}{120, 120, 120}
  \definecolor{gammacol}{RGB}{38, 110, 78}
  \draw[->, black, line width=0.6pt] (0, 0) -- (8.3, 0) node[right, black, font=\small] {$\mu_P$};
  \draw[->, black, line width=0.6pt] (0, 0) -- (0, 3.9) node[above, black, font=\small] {$\sigma_P$};
  \foreach \p in {(2.15,3.05), (2.55,3.28), (2.9,2.7), (2.35,2.45), (3.15,3.1),
                  (3.5,2.6), (3.75,2.95), (4.05,2.4), (4.35,2.75), (3.05,2.25),
                  (3.9,2.15), (2.75,3.0), (2.45,1.8), (3.3,1.95), (3.8,1.7),
                  (4.3,1.95), (4.75,1.7), (5.1,1.6), (4.55,1.5), (5.35,1.3),
                  (2.25,1.6), (3.4,0.9), (4.0,0.82), (4.6,0.72), (5.15,0.64)}
     \fill[cloudgray] \p circle (1.5pt);
  \node[isogray, font=\scriptsize, anchor=west] at (4.55, 3.05) {Point cloud represents $o$--$d$ paths};
  \draw[black, thick] plot[smooth, tension=0.7]
     coordinates {(1.4,3.0) (1.5,2.55) (1.68,2.1) (1.9,1.72) (2.15,1.42)
                  (2.38,1.22) (2.6,1.1) (2.95,0.92) (3.5,0.72) (4.6,0.55) (5.9,0.46)};
  \node[black, font=\scriptsize, anchor=west] at (0.45, 2.6) {Pareto};
  \node[black, font=\scriptsize, anchor=west] at (0.4, 2.3) {frontier};
  \draw[isogray, dashed] (0.8, 3.3) -- (7.4, 0);
  \draw[isogray, dashed] (0.8, 2.0) -- (4.8, 0);
  \node[isogray, font=\scriptsize, rotate=-26] at (6.5, 0.62) {slope $-1/\lambda$};
  \fill[isogray] (7.4, 0) circle (1.2pt);
  \fill[isogray] (4.8, 0) circle (1.2pt);
  \node[isogray, anchor=north, font=\small] at (4.8, -0.04) {$w^\star$};
  \node[isogray, anchor=north, font=\small] at (7.4, -0.04) {$w(P^{\mathrm{nom}})$};
  \draw[<->, thick, gammacol] (2.85, 1.1) -- (4.95, 1.1);
  \node[gammacol, anchor=south, font=\small] at (3.9, 1.16) {$\Gamma$};
  \fill[riskred] (1.4, 3.0) circle (2.2pt);
  \node[riskred, anchor=south west, font=\small] at (1.5, 3.05) {$P^{\mathrm{nom}}$};
  \fill[relblue] (2.6, 1.1) circle (2.2pt);
  \node[relblue, anchor=north east, font=\small] at (2.52, 1.02) {$P^\star$};
\end{tikzpicture}%
}
\caption{Reliability in the M-SD objective space. Each $o$--$d$ path is a point $(\mu_P, \sigma_P)$, and dashed lines are level sets of the M-SD cost $w = \mu_P + \lambda\sigma_P$ at different costs.}
\label{fig:gap-schematic}
\end{figure}
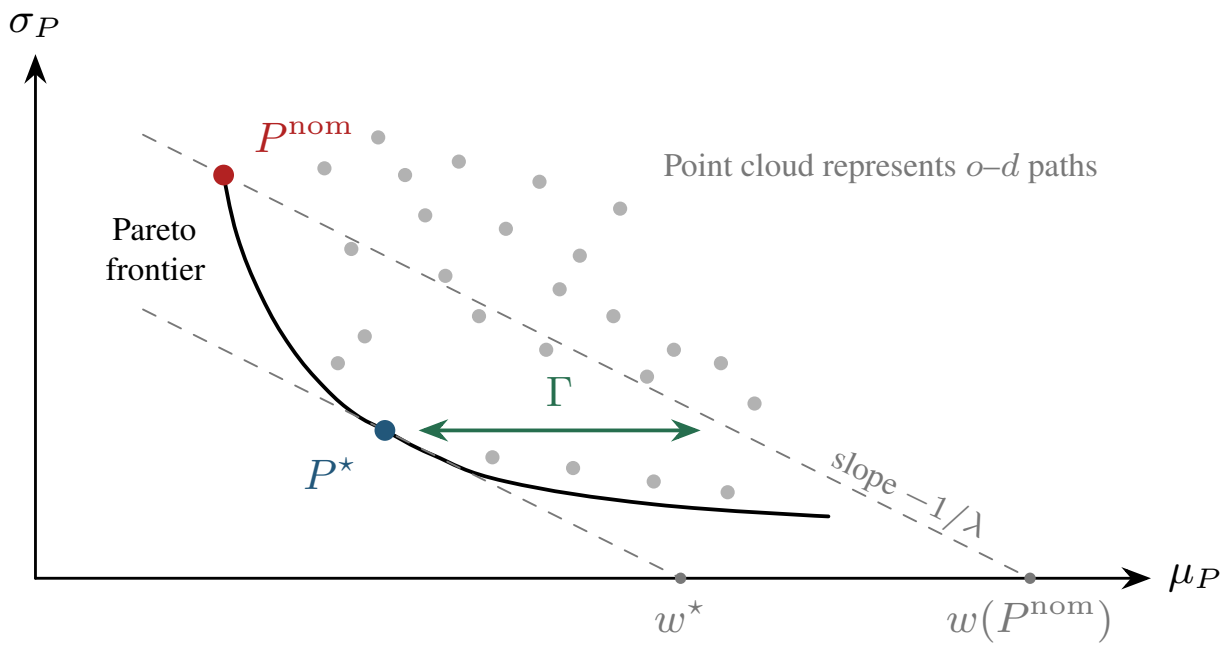

Formally, let $P^{\mathrm{nom}} \triangleq \argmin_{P \in \mathcal{P}_{od}} \mu_P$ be the nominal path, and recall the reliable path $P^\star$ from Section~\ref{sec:formulation}. We call
\begin{equation}
\Gamma \triangleq w(P^{\mathrm{nom}}) - w(P^\star) \;\geq\; 0
\label{eq:relgap}
\end{equation}
the \emph{reliability gap}, the price of nominal routing measured in the M-SD objective. When $\Gamma = 0$ the two optima coincide and reliable routing is vacuous, so the gap delimits the case on which our problem is non-trivial (Figure~\ref{fig:gap-schematic}).

We start by characterizing the single-path risk. Let $\mathrm{CoV}_e = \sigma_e / \mu_e$ and $\mathrm{CoV}(P) = \sigma_P / \mu_P$ be the \emph{coefficients of variation} of an edge and of a path. Let $q_e = \mu_e / \mu_P$ be the \emph{mean share} of edge $e$ along path $P$. Then, we define \emph{diversification factor} in Definition~\ref{def:nondiversifiable}.
\begin{definition}
\label{def:nondiversifiable}
The \emph{diversification factor} of path $P$ can be computed as
\begin{equation}
D(P) = H(P) + \bar{\rho}(P)\,\big(1 - H(P)\big) \;\in\; [0, 1],
\label{eq:dshare}
\end{equation}
where $H(P) = \sum_{e \in P} q_e^2$ is the Herfindahl index of its mean profile and $\bar{\rho}(P) = \sum_{e \neq e'} q_e q_{e'} R_{ee'} / (1 - H(P))$ is the share-weighted average correlation along $P$.
\end{definition}
Essentially, $D(P)$ measures the \emph{relative} variability of the whole path when aggregating the variability of its constituent edges. It tends to zero under full diversification (e.g., a long path of independent edges with equal mean shares) and equals one when no diversification occurs (e.g., a path with a single edge). Proposition~\ref{prop:cov-dp} makes this precise.

\begin{proposition}
\label{prop:cov-dp}
If pairwise correlations $R_{ee'} \geq 0$ for all $e, e' \in P$, then
{\small
\begin{equation}
D(P) \min_{e \in P} \mathrm{CoV}_e^2 \;\leq\; \mathrm{CoV}(P)^2 \;\leq\; D(P) \max_{e \in P} \mathrm{CoV}_e^2,
\label{eq:cov-dp}
\end{equation}
}
with equality throughout when all edge CoVs are equal.
\end{proposition}

Proposition~\ref{prop:cov-dp} concerns a single path, whereas the reliability gap $\Gamma$ compares the nominal and reliable optima. The gap can never exceed the risk that nominal routing itself carries: since $P^{\mathrm{nom}}$ minimizes the mean, rerouting to $P^\star$ cannot reduce the mean further and saves at most the scaled standard deviation that $P^{\mathrm{nom}}$ already carries, so $\Gamma \leq \lambda\,\sigma_{P^{\mathrm{nom}}}$. Dividing by $\mu_{P^{\mathrm{nom}}}$ and invoking Proposition~\ref{prop:cov-dp}, we can derive the relative gap is at most $\lambda\sqrt{D(P^{\mathrm{nom}})}$ times the largest edge CoV along $P^{\mathrm{nom}}$, which is formally shown as the upper bound in Theorem~\ref{thm:gap}. Consequently, when the nominal path is long, balanced, and weakly correlated, its risk diversifies away ($D(P^{\mathrm{nom}}) \to 0$) and the gap closes. A diversification factor bounded away from zero is thus necessary for reliable routing to carry any value.

The converse fails pointwise: a network may carry large $D(P^{\mathrm{nom}})$ yet offer no safer route, forcing $\Gamma = 0$. We therefore restrict attention to a class of instances that also provide such a route, defined next.
\color{black}

\begin{definition}
\label{def:class}
A reliable-OSSP instance belongs to class $\mathcal{C}(\kappa_{\min}, \kappa_{\max}, \theta, \pi)$ if (1) every edge of $P^{\mathrm{nom}}$ has $\mathrm{CoV}_e \in [\kappa_{\min}, \kappa_{\max}]$, (2) correlations $R_{ee'} \geq 0$ for all $e, e' \in P^{\mathrm{nom}}$, and (3) there exists path $P'$ satisfying
\begin{equation*}
\sigma_{P'} \leq (1 - \theta)\,\sigma_{P^{\mathrm{nom}}}, \mu_{P'} \leq (1 + \pi)\,\mu_{P^{\mathrm{nom}}},
\end{equation*}
where $\theta \in (0, 1]$ measures how much variability the detour removes and $\pi \geq 0$ measures how much extra mean it costs, both in relative terms.
\end{definition}

A matching lower bound comes from the detour that the class guarantees: rerouting to $P'$ sheds a $\theta$ fraction of the nominal risk for at most a $\pi$ increase in the mean. Together with the upper bound, this gives the following two-sided characterization.
\begin{theorem}[Two-sided characterization]
\label{thm:gap}
Denote $P = P^{\mathrm{nom}}$ for brevity. For every instance in $\mathcal{C}(\kappa_{\min}, \kappa_{\max}, \theta, \pi)$, the reliability gap $\Gamma$ is bounded by
\begin{equation}
\lambda\,\theta\,\kappa_{\min} \sqrt{D(P)} - \pi
\;\;\leq\;\; \frac{\Gamma}{\mu_{P}} \;\;\leq\;\;
\lambda\,\kappa_{\max} \sqrt{D(P)}.
\label{eq:twosided}
\end{equation}
\end{theorem}

In short, the gap is large only when two conditions meet: (1) the nominal path's risk cannot be averaged away, because either a few edges carry most of it or many edges are correlated, and (2) the network offers a route that trades that variability for a modest increase in mean. As with the minimum-gap assumption in bandit analysis, membership in $\mathcal{C}$ is assumed rather than verified, and the risk-concentrated instances in Section~\ref{sec:experiments} are built to exhibit it.

\color{black}

\section{Reliable LCB Algorithms}
\label{sec:algorithm}

We present \textsc{Reliable-LCB}, which adapts \emph{optimism in the face of uncertainty} \citep{lattimore2020bandit} to the M-SD objective. Because cost is minimized, the optimistic estimates are \emph{lower} confidence bounds on the unknown edge parameters. We develop the algorithm and its guarantees for the independent case, and outline the correlated extension in Section~\ref{subsec:corr-ext}.

Fix a confidence parameter $\delta \in (0, 1)$ and define $\iota \triangleq \ln(4mT/\delta)$. For each edge $e$ with $T_e$ samples collected so far, the confidence radii are
\begin{equation}
r_\mu(T_e) \triangleq \sqrt{\frac{\iota}{2\max\{1, T_e\}}}, \;
r_\sigma(T_e) \triangleq \sqrt{\frac{2\iota}{\max\{1, T_e - 1\}}},
\label{eq:radii}
\end{equation}
and, writing $\hat{\mu}_e$ and $\hat{\sigma}_e$ for the sample mean and sample standard deviation of edge $e$, the LCBs are
\begin{equation}
\lmu_e \triangleq \max\{0, \hat{\mu}_e - r_\mu(T_e)\}, \quad
\lsig_e \triangleq \max\{0, \hat{\sigma}_e - r_\sigma(T_e)\}.
\label{eq:lcb}
\end{equation}
At each round $t$, the algorithm plays the path that is optimal under these optimistic estimates,
\begin{equation}
P_t = \argmin_{P \in \mathcal{P}_{od}} \left\{ \sum_{e \in P} \lmu_e + \lambda \sqrt{\sum_{e \in P} \lsig_e^2} \right\},
\label{eq:pathselect}
\end{equation}
which is a shortest path problem under the M-SD objective, discussed in Section~\ref{subsec:oracle}. The algorithm additionally accepts a nonincreasing schedule $\beta_t \in (0, 1]$ to scale down both radii for faster convergence in practice, though the regret guarantees below are proved for $\beta_t \equiv 1$. Since $\Reg(T)/T \to 0$ does not imply that the selected path converges, full-size radii can keep the algorithm exploring, and shrinking them forces much earlier commitment to a single path. The complete procedure is presented in Algorithm~\ref{alg:reliable-lcb}.

\begin{algorithm}[htbp]
\DontPrintSemicolon
\linespread{1.18}\selectfont
\caption{\textsc{Reliable-LCB}}
\label{alg:reliable-lcb}
\KwIn{graph $G = (V, E)$, source $o$, sink $d$, horizon $T$, risk aversion $\lambda > 0$, confidence $\delta \in (0, 1)$, radius schedule $\{\beta_t\} \subseteq (0, 1]$ (default $\beta_t \equiv 1$)}
\KwOut{the final reliable path $P_T$}
$T_e, \hat{\mu}_e, S_e^{(2)}, \hat{\sigma}_e \gets 0 \;\, \forall e \in E$,\ \ $\iota \gets \ln(4mT/\delta)$\;
\For{$t = 1, \ldots, T$}{
  \For{$e \in E$, with $r_\mu, r_\sigma$ from \eqref{eq:radii}}{
    $\lmu_e \gets \max\{0, \hat{\mu}_e - \beta_t \, r_\mu(T_e)\}$\;
    $\lsig_e \gets \max\{0, \hat{\sigma}_e - \beta_t \, r_\sigma(T_e)\}$\;
  }
  $P_t \gets \argmin_{P \in \mathcal{P}_{od}} \big\{ \sum_{e \in P} \lmu_e + \lambda \sqrt{\sum_{e \in P} \lsig_e^2} \big\}$\;
  play $P_t$, observe $\{X_{e,t}\}_{e \in P_t}$\;
  \For{$e \in P_t$}{
    $T_e \gets T_e + 1$,\ \ $\hat{\mu}_e \gets \hat{\mu}_e + (X_{e,t} - \hat{\mu}_e)/T_e$\;
    $S_e^{(2)} \gets S_e^{(2)} + X_{e,t}^2$\;
    \lIf{$T_e \geq 2$}{$\hat{\sigma}_e \gets \sqrt{\max\{0, (S_e^{(2)} - T_e \hat{\mu}_e^2)/(T_e - 1)\}}$}
  }
}
\end{algorithm}

\subsection{The M-SD Shortest Path Oracle}
\label{subsec:oracle}

The oracle problem \eqref{eq:pathselect} is an M-SD shortest path problem with given edge means and standard deviations. The \emph{non-additive} standard deviation term invalidates Bellman's principle of optimality, so Dijkstra-style labeling no longer applies. However, it admits an exact Mixed-Integer Second-Order Cone Programming (MISOCP) formulation:
\begin{align}
\min_{x, w, \tau} \quad & \sum_{e \in E} \mu_e x_e + \lambda \tau \label{eq:misocp-obj} \\
\text{s.t.} \quad & w_e = \sigma_e x_e, \quad \forall e \in E, \label{eq:misocp-w} \\
& \|w\|_2 \leq \tau, \label{eq:misocp-cone} \\
& \sum_{e \in \delta^+(v)} x_e - \sum_{e \in \delta^-(v)} x_e = b_v, \quad \forall v \in V, \label{eq:misocp-flow} \\
& x_e \in \{0, 1\}, \quad \forall e \in E, \quad \tau \geq 0, \label{eq:misocp-int}
\end{align}
where $\delta^+(v)$ and $\delta^-(v)$ denote the outgoing and incoming edges of vertex $v$, and the flow balance $b_v$ equals $1$ at the source, $-1$ at the sink, and $0$ otherwise. Constraint \eqref{eq:misocp-cone} is a second-order cone constraint.

Modern solvers such as Gurobi solve this MISOCP efficiently in small-to-medium networks. Alternatively, we implement an exact labeling oracle based on Pareto dominance over $(\mu, \sigma^2)$-labels \citep{martins1984multicriteria}. It is detailed in Appendix~C.

\subsection{Regret Analysis}
\label{subsec:regret}

We now present our main theoretical results. All detailed proofs are in Appendix~D.

The analysis conditions on a concentration event $\mathcal{E}$ under which, for every edge and every sample count, the sample mean and the sample standard deviation lie within their radii of the true values. Lemma~D.1 shows $\Prob[\mathcal{E}] \geq 1 - \delta$ by combining the concentration inequalities of \citet{hoeffding1963probability} for means and \citet{maurer2009empirical} for standard deviations with a union bound. Conditioned on $\mathcal{E}$, the LCB value of a path is optimistic, and the regret of a single round is controlled by the radii on the selected path (Lemma~D.2):
\begin{equation}
\Delta_t \triangleq w(P_t) - w^\star \leq \big(2 + 4\sqrt{2}\lambda\big) \sum_{e \in P_t} r_\mu\big(T_{e,t-1}\big),
\label{eq:inst-regret}
\end{equation}
where $T_{e,t-1}$ is the number of observations of edge $e$ before round $t$. The constant factor $2\big(1 + 2\sqrt{2}\lambda\big)$ has two sources. On $\mathcal{E}$ each edge is charged twice its radius, and $2\sqrt{2}$ bounds the ratio $r_\sigma(k) / r_\mu(k)$. Next, we show the regret bounds below.

\begin{theorem}[Gap-independent regret]
\label{thm:gap-independent}
Fix $\delta \in (0, 1)$. With probability at least $1 - \delta$, \textsc{Reliable-LCB} achieves
\begin{equation*}
\Reg(T) \leq \big(2\sqrt{2} + 8\lambda\big)\sqrt{mLT \cdot \iota},
\end{equation*}
where $\iota = \ln(4mT/\delta)$. Hence, $\Reg(T) = \widetilde{\mathcal{O}}\big( (1+\lambda)\sqrt{mLT} \big)$.
\end{theorem}

\begin{theorem}[Gap-dependent regret]
\label{thm:gap-dependent}
Let $\Delta_{\min} = \min_{P \neq P^\star} \big(w(P) - w^\star\big) > 0$. With probability at least $1 - \delta$,
\begin{align*}
\Reg(T) &= \mathcal{O}\left( \frac{(1 + \lambda)^2 m L \cdot \iota}{\Delta_{\min}} \right),
\end{align*}
where $\iota = \ln(4mT/\delta)$.
\end{theorem}

Theorem~\ref{thm:gap-independent} holds on every instance, while Theorem~\ref{thm:gap-dependent} replaces the $\sqrt{T}$ growth by a logarithmic one whenever $P^\star$ is separated from the best suboptimal path by a strictly positive gap $\Delta_{\min}$.

\subsection{Extension to the Correlated Case}
\label{subsec:corr-ext}
In the correlated setting of \eqref{eq:corr-risk}, the per-edge LCB on the standard deviation term is replaced by the path-level bound $\big\|(\hat{\sigma} - r_{\sigma,P})_+\big\|_{R_P}$, which is optimistic whenever all path correlations are nonnegative. The oracle prices covariances by replacing the cone constraint \eqref{eq:misocp-cone} with $\|C w\|_2 \leq \tau$, where $C^\top C = R$ is the Cholesky decomposition of $R$. The correlated oracle is still a MISOCP, and the gap-independent bound of Theorem~\ref{thm:gap-independent} carries over unchanged. The complete setting, algorithm, and analysis are in Appendix~E.

\color{black}

\section{Numerical Experiments}
\label{sec:experiments}

We evaluate \textsc{Reliable-LCB} on synthetic \emph{risk-concentrated instances} such that the reliability gap \eqref{eq:relgap} in Section~\ref{sec:characterization} is non-ignorable. Each instance concentrates risk on a few edges that the mean objective favors and bypass is available around each of them, so it belongs to the class $\mathcal{C}$ of Definition~\ref{def:class} by design rather than by assumption.

\subsection{Risk-Concentrated Instances}
\label{sec:instances}

Each instance is based on a directed grid with the source (sink) at the lower-left (upper-right) corner. All edges point right or up, so every source-sink path is monotone and uses the same number of edges. On this grid we place two structures, a scattered set of \emph{risk cells} and a \emph{corridor} threaded through a subset of these cells. Edge means are assigned so that the corridor is the lowest-mean path $P^{\mathrm{nom}}$, which confines the consequential decisions to the risk cells.
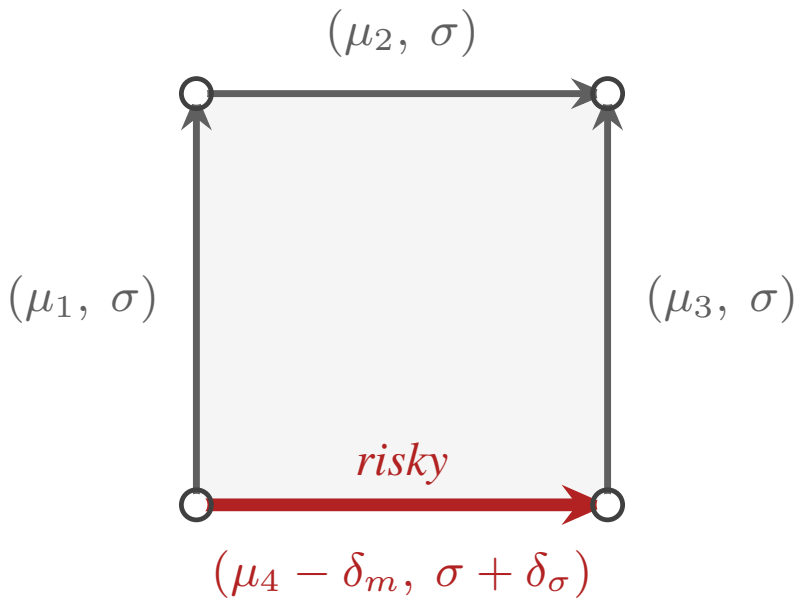
\begin{figure}[htbp!]
\centering
\begin{tikzpicture}[line cap=round, scale=0.8]
  \definecolor{riskred}{RGB}{178, 34, 34}
  \definecolor{bggray}{RGB}{95, 95, 95}
  \fill[black!4, rounded corners=1.5pt] (0, 0) rectangle (3.4, 3.4);
  \draw[-{Stealth[length=2.4mm, width=2mm]}, bggray, line width=1.3pt]
    (0, 0) -- (0, 3.4) node[midway, left=3pt, bggray] {\small $(\mu_1,\ \sigma)$};
  \draw[-{Stealth[length=2.4mm, width=2mm]}, bggray, line width=1.3pt]
    (0, 3.4) -- (3.4, 3.4) node[midway, above=3pt, bggray] {\small $(\mu_2,\ \sigma)$};
  \draw[-{Stealth[length=2.4mm, width=2mm]}, bggray, line width=1.3pt]
    (3.4, 0) -- (3.4, 3.4) node[midway, right=3pt, bggray] {\small $(\mu_3,\ \sigma)$};
  \draw[-{Stealth[length=3mm, width=2.6mm]}, riskred, line width=2.4pt]
    (0, 0) -- (3.4, 0) node[midway, below=4pt, riskred] {\small $(\mu_4 - \delta_m,\ \sigma + \delta_\sigma)$};
  \node[riskred] at (1.7, 0.34) {\small\emph{risky}};
  \foreach \p in {(0,0), (3.4,0), (0,3.4), (3.4,3.4)}
    \fill[white] \p circle (2.6pt) node[draw=black!75, circle, line width=0.9pt, inner sep=2pt] {};
\end{tikzpicture}
\caption{Illustration of one risk cell. Each $\mu_i$ is the edge's position-dependent background cost and $\sigma$ is the common background standard deviation. The risky edge trades a mean discount $\delta_m$ for a surcharge $\delta_\sigma$.}
\label{fig:gadget}
\end{figure}

\paragraph{Risk Cells.}
A risk cell is a unit cell of the grid whose bottom edge, the \emph{risky edge}, costs less in expectation than the same edge would cost outside a risk cell, while its standard deviation is raised well above that of every other edge. The remaining three edges of the cell are unaffected. See Figure~\ref{fig:gadget} for details. We scatter $K$ risk cells uniformly at random over the grid, subject to no two of them sharing an edge.

\paragraph{The Corridor.}
The corridor is constructed in two steps. The first step decides which risk cells it passes through. Identify each risk cell with the coordinates $(i, j)$ of its lower-left corner, and say that cell $(i', j')$ \emph{dominates} cell $(i, j)$ if $i' \geq i + 1$ and $j' \geq j + 1$. We take a longest chain of risk cells, each dominating the previous. Cells on this chain are called \emph{active}, and all remaining ones are \emph{decoys}. The second step fixes the route. The corridor runs from the source to the sink through the active cells in chain order, crossing each one along its risky edge and then its right edge. Between consecutive cells it follows a fixed Bresenham staircase \citep{bresenham1965algorithm}.

\paragraph{Distributional Structure.}
Every corridor edge carries the same background mean of $0.15$, and the mean of an off-corridor edge grows linearly in the average Manhattan distance of its two endpoints from the corridor. Each risky edge then costs $\delta_m \sim U[0.08, 0.11]$ less than its location would otherwise dictate. Since $\delta_m$ is smaller than the cost of leaving the corridor and returning, no optimal path ever visits a decoy, so decoys serve only to distract the learning algorithms. Every non-risky edge carries the same background noise $\sigma = 0.015$ regardless of position, while the standard deviation $\sigma + \delta_\sigma$ of a risky edge is drawn from the \emph{two-band} mixture $0.3 \cdot U[0.03, 0.05] + 0.7 \cdot U[0.18, 0.25]$. Given its two moments (with feasibility rejection sampling), every edge cost is Beta distributed on $[0,1]$, moment-matched\looseness=-1\relax. At our risk level, a draw from the high band costs more in $\lambda \sigma_P$ than the discount saves in $\mu_P$, so the M-SD optimum bypasses that cell, while a draw from the low band is worth taking. Exact values of all instance constants are in Appendix~F (Table~F.1).

\paragraph{Correlated Instances.}
The correlated instances reuse the same structure with the same marginal distributions, except that $\sigma + \delta_\sigma$ on the risky edges are drawn from a single band $U[0.08, 0.12]$. All risky edges are then pairwise correlated at a common target $\rho$, and every other pair stays independent. This intermediate band places each risk cell near the accept-reject boundary, so correlation can flip the decision. Since $\rho$ is not a free variable given the marginals, we clamp each pair at what its marginals admit and recover a valid correlation matrix $R$ by alternating projection \citep{higham2002computing}. Each round the costs on a path are drawn jointly rather than edge by edge, from a \emph{Gaussian copula} that couples the prescribed Beta marginals according to $R$ (Appendix~F).

\begin{figure}[htbp!]
\centering
\includegraphics[width=0.95\columnwidth]{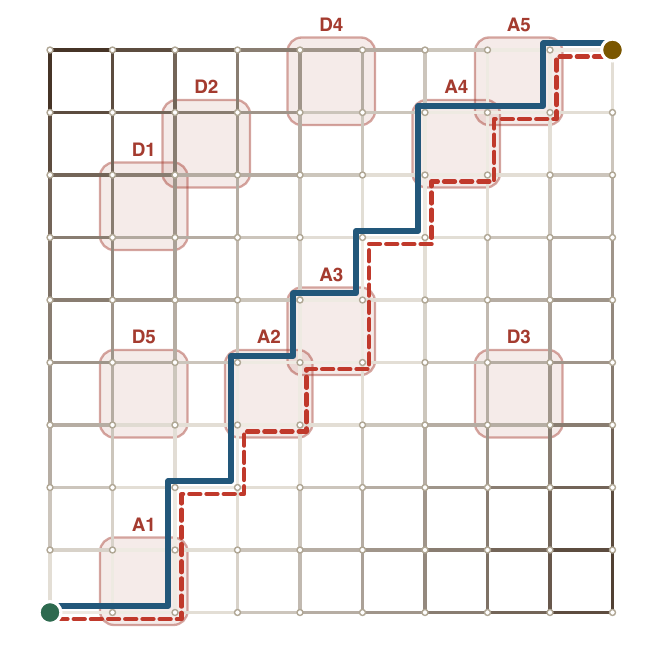}
\caption{A sampled instance of the independent case, drawn at grid size $10 \times 10$ with $K = 10$. Shaded cells are the risk cells: A1 to A5 form the active chain and D1 to D5 are decoys. Edge color darkens with expected cost, which grows away from the corridor. The mean optimal path $P^{\mathrm{nom}}$ (in red) takes all five risky edges on the corridor, while the M-SD optimal path $P^*$ (in blue) bypasses the bottom edges of risk cells A2, A3, and A4.}
\label{fig:instance}
\end{figure}

Figure~\ref{fig:instance} illustrates the structure on an instance of the independent case.

\subsection{Experimental Setup}
We state only the key settings and parameters, deferring the full setup to Appendix~F\null. Each learning run lasts $T = 1000$ rounds on a $15 \times 15$ grid with $K = 15$ risk cells, and every configuration is averaged over 20 random realizations.

\paragraph{Metrics.}
We evaluate every selected path by its CVaR at level $\alpha=0.05$, as defined in \eqref{eq:cvar} and estimated by Monte Carlo. The risk-aversion parameter is the Gaussian-matching value $\lambda = k(\alpha) \approx 2.063$. We additionally report the cumulative pseudo-regret $\Reg(T)$ of \eqref{eq:regret}. To compare across instances, we normalize the CVaR by that of the reliable optimum $P^\star$ and the regret by $w^\star$, since both denominators are known in construction with fixed underlying distributions.

\paragraph{Algorithms.}
\textsc{Reliable-LCB} calls the exact labeling oracle in the independent case, and its counterpart \textsc{Correlated-Reliable-LCB} calls the MISOCP oracle in Section~\ref{subsec:corr-ext}. We compare it against two baselines. \textsc{Nominal-LCB} is the identical LCB loop applied to means only, so its oracle reduces to a shortest-path computation on the acyclic grid. Reliable $\varepsilon$-greedy keeps the M-SD objective and the labeling oracle but replaces optimism with the standard random exploration, with the constant $\varepsilon = 0.05$. More values of $\varepsilon$ are reported in Appendix~G with regret-reliability trade-off. Appendix~C states both baselines in full. Both LCB algorithms down-scale the confidence radii of \eqref{eq:radii} by a polynomial scheduler $\beta_t = (t+1)^{-q}$ to accelerate convergence in practice. Appendix~G reports the sensitivity to the decay power $q$.

\subsection{Results}
\begin{figure}[htbp!]
\centering
\includegraphics[width=0.95\columnwidth]{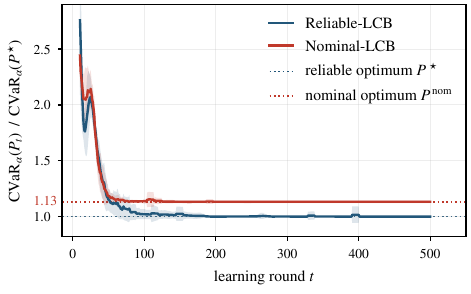}
\caption{Averaged and normalized CVaR of the selected path over learning rounds, with $K = 15$ risk cells.}
\label{fig:cvar}
\end{figure}

As shown in Figure~\ref{fig:cvar}, we track the CVaR of the path selected in each round. Per-instance curves are smoothed by a 10-round moving average and then aggregated across the 20 instances as mean $\pm$ one standard deviation. Both curves fall steeply over the first 50 rounds of exploration and then separate. \textsc{Reliable-LCB} keeps descending and converges to 1, the normalized CVaR of the reliable optimum $P^\star$, while \textsc{Nominal-LCB} levels off about 13\% higher, at the level of the nominal optimum $P^{\mathrm{nom}}$. Each algorithm nearly attains its own objective, so the persistent gap between the two curves reproduces the ground-truth gap between the two optima. Thus, \textsc{Reliable-LCB} learns a more reliable path.

\begin{figure}[htbp!]
\centering
\includegraphics[width=0.95\columnwidth]{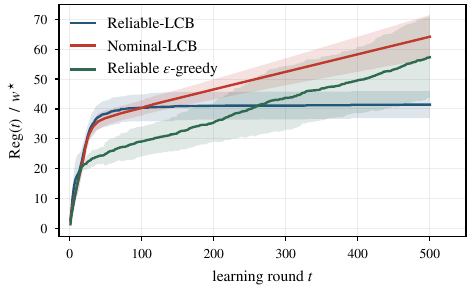}
\caption{Normalized cumulative pseudo-regret \eqref{eq:regret} over learning rounds, averaged across 20 random instances with $K = 15$ risk cells.}
\label{fig:regret}
\end{figure}

Figure~\ref{fig:regret} shows the cumulative pseudo-regret of \eqref{eq:regret} over learning rounds, which scores all three algorithms against the same optimal risk $w^\star$. \textsc{Reliable-LCB} flattens near round 100 once it commits to $P^\star$ and stays flat to the horizon, in line with the sublinear guarantee of Theorem~\ref{thm:gap-independent}. Its competitors climb linearly instead, each for a different reason. \textsc{Nominal-LCB} commits just as fast, but every round spent on $P^{\mathrm{nom}}$ pays the reliability gap $\Gamma$ of \eqref{eq:relgap}. Reliable $\varepsilon$-greedy does identify $P^\star$ on most instances, yet its constant exploration keeps paying a fixed per-round regret. Both baselines overtake \textsc{Reliable-LCB} before round 300 and never fall back below it.

\begin{figure}[htbp!]
\centering
\includegraphics[width=0.95\columnwidth]{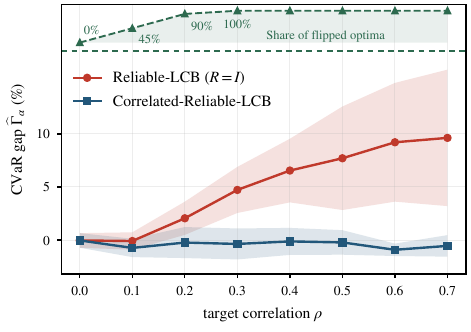}
\caption{Averaged CVaR gaps of both \textsc{Reliable-LCB} and \textsc{Correlated-Reliable-LCB} to the correlated optimum across the correlation sweep.}
\label{fig:phase}
\end{figure}

To evaluate our algorithms in the correlated case, we sweep the common target correlation $\rho$ and run both \textsc{Reliable-LCB} and \textsc{Correlated-Reliable-LCB} on the correlated instance variant from Section~\ref{sec:instances}. Figure~\ref{fig:phase} reports $\widehat{\Gamma}_{\alpha}$, the CVaR gap between an algorithm's final path and the ground-truth correlated optimum. The gaps are averaged over 20 random instances, and the same instances are reused at every value of $\rho$, so the sweep is paired. Even at $\rho=0.1$, the true optimum already differs from the independent-case optimum on 45\% of the instances, and by $\rho = 0.3$, it flips on every instance, as shown in the flipped-optima curve in Figure~\ref{fig:phase}. The naive \textsc{Reliable-LCB} with the misspecified matrix $R = I$ still converges, but to an incorrect path whose CVaR exceeds that of the correlated optimum by up to roughly 10\%, and with a wider error band. In contrast, \textsc{Correlated-Reliable-LCB}, which receives the true $R$, tracks the correlated optimum across the whole sweep. The comparison demonstrates both the necessity and the effectiveness of the correlated extension.

The main text reports only the results that carry the storyline. Appendix~G collects the extended experiments, including the sensitivity analysis of $K$ and more.

\section{Conclusion and Future Work}
This paper introduced and analyzed the Reliable-OSSP problem, in which a learner must identify risk-aware shortest paths under bandit feedback. Our results support two broader observations. First, the value of risk-aware routing is governed by the structure of path variance, and it arises only when variability is concentrated on a few edges or correlated across many. Second, a reliability objective shifts the appropriate performance criterion from average-case to worst-case behavior, replacing the mean of the cost distribution with its tail through CVaR. Future work includes learning the correlation matrix online and evaluating real-world networks.

\clearpage
\section*{Ethical Statement}
This study combines theoretical analysis with experiments on synthetic networks. It does not involve human participants, use personal data, or evaluate real-world deployments. Before the method is deployed in practice, it requires real-world calibration, such as estimating edge-cost means, standard deviations, and correlations from historical data on the target network.

\bibliography{references}

\end{document}


\maketitle

\setcounter{tocdepth}{1}
\tableofcontents

\section{Extended Literature Review}
\label{app:literature}

The problem studied in this paper lies at the intersection of stochastic routing,
reliable shortest paths, online learning, and combinatorial bandits. These
literatures use similar terminology for materially different models. We therefore
separate results for random edge costs on a fixed graph from stochastic shortest
path models with random state transitions, and we distinguish static reliable
routing from repeated routing with unknown edge-cost distributions.

\subsection{Stochastic Shortest Path (SSP)}

In the random-edge-cost interpretation of SSP, the graph is fixed and the cost of
a path is random. Early work includes probabilistic shortest-path models
\citep{appref_frank1969} and the path optimality index of
\citet{sigal1980stochastic}, who studied independent random arc lengths on a
directed acyclic network. \citet{polychronopoulos1996stochastic} considered a
recourse model in which decisions may adapt after arc costs are revealed and
provided dynamic programming algorithms, complexity results, and heuristics.

A second literature uses the term SSP for an undiscounted Markov decision process
with random state transitions. We treat that distinct thread separately in
Section~\ref{app:mdp-ssp}. Our model belongs to the first, random-cost
interpretation: the graph transitions are deterministic, a loop-free
source-destination path is selected in each round, and the unknown edge-cost
moments are learned from repeated semi-bandit observations.

\subsection{Stochastic Shortest Path as a Markov Decision Process}
\label{app:mdp-ssp}

A distinct literature uses SSP to denote an undiscounted Markov decision process
with an absorbing goal state, in which actions induce stochastic transitions and a
policy is selected rather than a fixed path. \citet{bertsekas1991analysis}
established basic convergence and uniqueness results under proper-policy
conditions, and \citet{guillot2020stochastic} studied the associated polyhedral
and combinatorial structure. Online versions have been studied as goal-oriented
reinforcement learning: representative frequentist and adversarial results include
\citet{neu2010online,neu2012adversarial,rosenberg2019online},
\citet{appref_tarbouriech2020}, and \citet{appref_rosenberg2020}, and posterior
sampling was studied by \citet{appref_jafarnia2023}.

Risk-sensitive versions of
the MDP model include nested coherent-risk total-cost criteria
\citep{appref_ahmadi2021}, CVaR-aware SSP \citep{appref_meggendorfer2022}, and a
variance-penalized criterion \citep{appref_piribauer2022}.

All of these learn or control stochastic transition dynamics and may act adaptively after visiting intermediate states. Our setting instead has deterministic transitions and commits
to a loop-free path before the round's edge costs are revealed.

\subsection{Online Shortest Path (OSP)}
\label{app:online-sp}

Online shortest path considers repeated path selection under a regret criterion,
and the literature splits by how the edge costs are generated. Under
\emph{adversarial} edge losses, \citet{appref_takimoto2003} developed
multiplicative-update methods over paths, and \citet{appref_awerbuch2004} studied
adaptive routing with end-to-end feedback. \citet{gyorgy2007online} considered
several partial-monitoring models: their regret is of order $\sqrt{T}$ under
semi-bandit feedback, where the losses of the selected edges are observed, and of
order $T^{2/3}$ under their restricted bandit model, where only the aggregate path
loss is observed. \citet{appref_audibert2014} placed these questions within the
broader framework of online combinatorial optimization. All of these results
assume additive losses.

Under a \emph{stationary stochastic} model with unknown parameters,
\citet{appref_gai2012} formulated combinatorial network problems as bandits with
linear rewards and individual observations, and \citet{appref_talebi2018} studied
stochastic online shortest path routing under different feedback models and
quantified the value of edge-level feedback. Reliability has also entered the
online setting: \citet{appref_jiang2023} learned unknown travel-time distributions
while optimizing on-time-arrival reliability. Closest to our setting,
\citet{lagos2025online} studied online shortest paths under an expected-cost
objective and proposed Thompson-sampling methods, including Gaussian-process models
that transfer information across spatially correlated arcs. The correlation in their paper affects only statistical estimation, the objective remains additive, and the
offline oracle remains an ordinary shortest path sub-routine.

Our setting lies at the intersection these lines leave open: online learning of a
\emph{nonadditive} mean--standard-deviation objective, a principle surrogate of the upper-tail
CVaR criterion. Relative to \citet{lagos2025online} we keep the
online stochastic shortest path setting but replace the expected-cost objective
with a risk-aware one, changing the regret analysis. It further pushes correlation into the objective itself and breaks the additivity that Dijkstra-style algorithms rely on, utlimately. Relative to \citet{appref_jiang2023}, the only prior
online treatment of reliability, we move beyond the on-time arrival to a
general non-additive risk criterion with a combinatorial oracle.

\subsection{Reliable Shortest Path}
\label{app:reliable-sp}

Static reliable-routing models (i.e., no online learning) take the edge
distributions or moments as given. The objective we adopt belongs to the
\emph{mean-dispersion} family, which augments expected cost with a multiple of a
spread statistic: variance or standard deviation. \citet{sen2001mean} introduced
the mean-variance model for route guidance, and \citet{khani2015exact} gave an
exact iterative labeling method for the mean-standard-deviation (M-SD) problem
under independent link travel times, noting that the mean-variance efficient
frontier it scans can be exponentially large. With correlated travel times,
\citet{xing2011finding} used Lagrangian methods and \citet{appref_zhang2019}
developed an exact algorithm for the correlated M-SD problem. More recently,
\citet{appref_leiva2026} proposed an exact pulse-based framework for reliable
shortest path variants with nonnegative travel-time correlations and resource
constraints. For independent Gaussian costs, \citet{appref_nikolova2006} related
these objectives to bicriteria path optimization and obtained quasi-polynomial
exact algorithms.

Reliability has also been formalized through other criteria. Deadline-based
formulations maximize the probability of on-time arrival \citep{fan2005arriving}.
More generally, \citet{appref_parmentier2014} handled a broad class of risk
measures, including CVaR, via stochastic lower bounds, and
\citet{appref_chicoisne2018} developed sample-average-approximation and
decomposition methods for CVaR- and entropic-risk shortest paths with correlated
arc lengths. A distributionally robust strand instead hedges against distribution
misspecification \citep{appref_wang2020,appref_filippi2025}, paralleling the
worst-case CVaR bound that underlies our M-SD surrogate
(Proposition~4.2).

All of these are static: the moments, distributions, or ambiguity sets are
specified in advance. Our setting instead learns unknown edge means and standard
deviations online, and in the correlated extension the known correlation matrix
enters the path-risk objective itself, changing both the optimization oracle and
the regret analysis.

\subsection{Combinatorial and Risk-Aware Bandits}
\label{app:bandits}

Our method draws on two bandit literatures. The first concerns \emph{combinatorial
structure}. The stochastic CMAB framework represents a feasible action as a subset
of base arms \citep{chen2013combinatorial}. For additive semi-bandit rewards,
\citet{appref_kveton2015} established tight regret bounds, and
\citet{combes2015combinatorial} proposed ESCB (Efficient Sampling for
Combinatorial Bandits), whose confidence indices exploit
the linear combinatorial structure to improve regret guarantees. Nonlinear
objectives are covered more directly by \citet{appref_chen2016general}, who allow
the expected reward to depend on the full base-arm distributions and estimate them
through stochastic-dominance confidence bounds. Dependence among base-arm outcomes
has also been used to sharpen learning: \citet{appref_degenne2016} considered known
covariance, \citet{appref_perrault2020} developed a covariance-adaptive algorithm
for unknown covariance, and \citet{appref_zhou2024} studied computationally
efficient covariance-adaptive semi-bandit algorithms. In all of these works, the realized
payoff is additive and covariance affects only statistical efficiency or instance
complexity. Adversarial combinatorial bandits with aggregate feedback were studied
by \citet{cesabianchi2012combinatorial} and, more generally, by
\citet{appref_audibert2014}.

The second literature concerns a \emph{risk objective}, replacing expected reward
by a dispersion or tail-risk criterion. \citet{appref_galichet2013} introduced a
CVaR-based arm-selection criterion, and \citet{appref_baudry2021} developed
asymptotically optimal Thompson-sampling strategies for bounded CVaR bandits.
Mean-variance bandits were studied by \citet{appref_sani2012} and
\citet{appref_vakili2016}, with Thompson sampling analyzed by
\citet{appref_zhu2020}. \citet{appref_cassel2023} provided a general framework for
bandit objectives beyond cumulative reward, including CVaR, mean-variance, and the
Sharpe ratio, and \citet{appref_hu2025} revisited the finite-armed mean-variance
problem under broader distributional assumptions. These papers concern selection of
a single arm. Continuous mean-covariance bandits \citep{appref_du2021} allow
weighted actions but with an action and feedback structure different from path
selection. Risk-aware objectives have also been studied for combinatorial actions:
\citet{appref_ayyagari2023} analyzed stochastic combinatorial semi-bandits under a
CVaR objective for Gaussian and bounded base-arm rewards. A related but distinct safety formulation
is given by \citet{appref_hou2023}, who impose an anytime high-probability variance
budget on every selected action rather than penalizing variance in the objective.

Two features separate our problem from both lines. First, whereas the combinatorial
literature uses covariance only to sharpen \emph{estimation}, in our correlated
model covariance enters the risk \emph{objective} itself, so a path's cost is
nonlinear in the base-arm statistics. Second, prior risk-aware combinatorial
bandits, including \citet{appref_ayyagari2023}, treat neither shortest-path action
families with exact oracles nor a correlated risk objective.
Consequently, standard linear-CMAB analyses do not directly control the
simultaneous estimation of the mean and dispersion components required by our
path-risk objective, which is what our algorithm and analysis provide.

\section{Proofs of the Characterization Propositions}
\label{app:prop-proofs}

\subsection{Proofs for the CVaR Surrogate}

\begin{proof}[Proof of Proposition~4.1]
If $\sigma = 0$, then $X = \mu$ almost surely and the claim is immediate. Assume $\sigma > 0$. Write $X = \mu + \sigma Z$ with $Z \sim N(0, 1)$ and let $a = \Phi^{-1}(1-\alpha)$. Since the Gaussian distribution is continuous, $\Prob[Z \geq a] = \alpha$ and $\VaR_\alpha(X) = \mu + \sigma a$. Moreover,
\begin{equation*}
\E[Z \mid Z \geq a]
= \frac{1}{\alpha}\int_a^\infty z\varphi(z)\,dz
= \frac{\varphi(a)}{\alpha},
\end{equation*}
where the last equality follows from $\varphi'(z) = -z\varphi(z)$. Therefore,
\begin{equation*}
\CVaR_\alpha(X) = \mu + \sigma\,\frac{\varphi(a)}{\alpha}
= \mu + \sigma\,\frac{\varphi\big(\Phi^{-1}(1-\alpha)\big)}{\alpha}.
\end{equation*}
This is the claimed identity. Hence, over Gaussian path-cost distributions, minimizing $\CVaR_\alpha$ is exactly the same as minimizing the M-SD objective with $\lambda = k(\alpha)$.
\end{proof}

\begin{proof}[Proof of Proposition~4.2]
For a distribution with atoms, we use the standard upper-tail CVaR defined by the Rockafellar--Uryasev variational formula \citep{rockafellar2000optimization}
\begin{equation*}
\CVaR_\alpha(X) = \min_{z \in \R} \left\{ z + \frac{1}{\alpha}\E\big[(X-z)_+\big] \right\}.
\end{equation*}
For continuous distributions, this agrees with the conditional-expectation expression used in the main text. If $\sigma=0$, then $X=\mu$ almost surely and the result is immediate, so assume $\sigma>0$.

\emph{Upper bound.} Scarf's inequality \citep{scarf1958min} gives, for every $z\in\R$,
\begin{equation*}
\E\big[(X-z)_+\big]
\leq \frac{\sqrt{(z-\mu)^2+\sigma^2}-(z-\mu)}{2}.
\end{equation*}
Let $d=z-\mu$. Substitution into the variational formula yields
\begin{equation*}
\CVaR_\alpha(X)
\leq \min_{d\in\R} g(d),
\qquad
g(d) \triangleq \mu + \left(1-\frac{1}{2\alpha}\right)d
      + \frac{1}{2\alpha}\sqrt{d^2+\sigma^2}.
\end{equation*}
The function $g$ is strictly convex, and
\begin{equation*}
g'(d) = 1-\frac{1}{2\alpha}
       + \frac{d}{2\alpha\sqrt{d^2+\sigma^2}}.
\end{equation*}
Thus its unique minimizer is
\begin{equation*}
d^\star = \frac{\sigma(1-2\alpha)}{2\sqrt{\alpha(1-\alpha)}},
\end{equation*}
and direct substitution gives
\begin{equation*}
\CVaR_\alpha(X) \leq g(d^\star)
= \mu + \sigma\sqrt{\frac{1-\alpha}{\alpha}}.
\end{equation*}
This is the claimed upper bound, with the same constant as in \citet{elghaoui2003worst}.

\emph{Tightness.} Define
\begin{equation*}
x_- = \mu-\sigma\sqrt{\frac{\alpha}{1-\alpha}},
\qquad
x_+ = \mu+\sigma\sqrt{\frac{1-\alpha}{\alpha}},
\end{equation*}
and let $X$ take $x_-$ with probability $1-\alpha$ and $x_+$ with probability $\alpha$. A direct calculation gives $\E[X]=\mu$ and $\mathrm{Var}(X)=\sigma^2$. For every $z\in[x_-,x_+]$,
\begin{equation*}
z+\frac{1}{\alpha}\E[(X-z)_+]
= z+\frac{1}{\alpha}\,\alpha(x_+-z)=x_+.
\end{equation*}
If $z<x_-$, both atoms exceed $z$, and the variational objective is
$z+(\mu-z)/\alpha$, which is decreasing in $z$ and hence is at least its value $x_+$ at $z=x_-$. If $z>x_+$, the objective equals $z>x_+$. Therefore, the variational formula gives $\CVaR_\alpha(X)=x_+=\mu+c(\alpha)\sigma$.

The upper bound holds for every distribution with the prescribed first two moments, and the two-point distribution attains it. Consequently, the worst-case $\CVaR_\alpha$ over that moment class is exactly $\mu+c(\alpha)\sigma$, which proves the stated optimization equivalence.
\end{proof}

\subsection{Proofs for the Reliability Gap}

\begin{proof}[Proof of Proposition~4.4]
Fix a path $P$ and write $q_e = \mu_e / \mu_P$ for the mean shares of Definition~4.3. The coefficients of variation are well defined, that is $\mu_e > 0$ for every $e \in P$, so the shares are positive and sum to one. If $P$ consists of a single edge $e$, use the natural extension $D(P)=1$, and then $\mathrm{CoV}(P)=\mathrm{CoV}_e$, so both bounds and the equality statement are immediate. Hence, assume that $P$ contains at least two edges. Let $\sigma_P$ denote the standard deviation of the total cost of $P$, so that
\begin{equation}
\sigma_P^2 = \mathrm{Var}\Big( \sum_{e \in P} X_e \Big) = \sum_{e \in P} \sum_{e' \in P} \sigma_e \, \sigma_{e'} \, R_{ee'}.
\label{eq:path-var}
\end{equation}
This is the variance of a sum combined with $\mathrm{Cov}(X_e, X_{e'}) = \sigma_e \sigma_{e'} R_{ee'}$ and $R_{ee} = 1$, and it reduces to $\sum_{e \in P} \sigma_e^2$ when the edges of $P$ are independent.

\emph{Step 1: an exact expansion of $\mathrm{CoV}(P)^2$.} Each edge standard deviation factors into a share and an edge coefficient of variation, $\sigma_e = q_e \, \mathrm{CoV}_e \, \mu_P$. Dividing \eqref{eq:path-var} by $\mu_P^2$ therefore gives the identity
\begin{equation}
\mathrm{CoV}(P)^2 = \sum_{e \in P} \sum_{e' \in P} q_e \, q_{e'} \, \mathrm{CoV}_e \, \mathrm{CoV}_{e'} \, R_{ee'}.
\label{eq:cov-expand}
\end{equation}
This step is algebra and uses no assumption on the correlations. It says that the relative variance of a path is determined by three ingredients only, the mean shares, the edge coefficients of variation, and the correlations along the path.

\emph{Step 2: $D(P)$ is the same quadratic form.} Splitting the double sum below into its diagonal and off-diagonal parts and using $R_{ee} = 1$,
\begin{equation}
\sum_{e \in P} \sum_{e' \in P} q_e \, q_{e'} \, R_{ee'}
= \underbrace{\sum_{e \in P} q_e^2}_{= \, H(P)}
+ \underbrace{\sum_{e \neq e'} q_e \, q_{e'} \, R_{ee'}}_{= \, \bar{\rho}(P) \, (1 - H(P))}
= D(P),
\label{eq:dp-quad}
\end{equation}
where the second underbrace follows from the definition of $\bar{\rho}(P)$ and the positive normalizer
\begin{equation*}
\sum_{e \neq e'}q_eq_{e'}
=\left(\sum_e q_e\right)^2-\sum_e q_e^2
=1-H(P)>0.
\end{equation*}
Comparing \eqref{eq:cov-expand} with \eqref{eq:dp-quad}, the diversification factor is the same weighted sum as the path coefficient of variation with every $\mathrm{CoV}_e$ set to one.

\emph{Step 3: termwise comparison.} Set
\begin{equation*}
c_{\min} = \min_{e\in P}\mathrm{CoV}_e,
\qquad
c_{\max} = \max_{e\in P}\mathrm{CoV}_e.
\end{equation*}
Because coefficients of variation are nonnegative, $0\leq c_{\min}\leq \mathrm{CoV}_e\leq c_{\max}$ for every $e\in P$. Hence, for all $e,e'\in P$,
\begin{equation*}
c_{\min}^2
\leq \mathrm{CoV}_e\mathrm{CoV}_{e'}
\leq c_{\max}^2.
\end{equation*}
Every coefficient $q_eq_{e'}R_{ee'}$ in \eqref{eq:cov-expand} is nonnegative by the hypothesis $R_{ee'}\geq0$. Therefore, termwise comparison and \eqref{eq:dp-quad} give
\begin{equation*}
c_{\min}^2D(P)
\leq \mathrm{CoV}(P)^2
\leq c_{\max}^2D(P),
\end{equation*}
which is exactly \textup{(7)}. If all edge coefficients of variation equal a common value $c$, then every factor $\mathrm{CoV}_e\mathrm{CoV}_{e'}$ in \eqref{eq:cov-expand} equals $c^2$, so both inequalities are equalities and $\mathrm{CoV}(P)^2=c^2D(P)$.

Two remarks on Definition~4.3 follow from \eqref{eq:dp-quad}. First, the quadratic representation gives the single-edge value $D(P)=1$ used above without requiring the undefined ratio $0/0$. Second, it gives the stated range $D(P) \in [0, 1]$ for every correlation matrix: the lower bound follows because $R_P$ is positive semidefinite and $D(P)$ is its quadratic form at the share vector, while the upper bound follows from $R_{ee'} \leq 1$ and $q_e \geq 0$, which imply $D(P) \leq \sum_{e,e'} q_e q_{e'} = 1$.
\end{proof}

\begin{proof}[Proof of Theorem~4.6]
Write $P = P^{\mathrm{nom}}$ as in the statement. If either optimum is attained by several paths, fix one of each, since only their optimality is used below. Condition (1) of Definition~4.5 makes the coefficients of variation along $P$ well defined and places them in $[\kappa_{\min}, \kappa_{\max}]$, so the extreme values of Proposition~4.4 obey
\begin{equation}
\kappa_{\min} \;\leq\; \min_{e \in P} \mathrm{CoV}_e
\qquad \text{and} \qquad
\max_{e \in P} \mathrm{CoV}_e \;\leq\; \kappa_{\max},
\label{eq:class-kappa}
\end{equation}
and condition (2) supplies the hypothesis of that proposition on $P$. Both bounds of the theorem are read off one identity, which we record first.

\emph{A variational form of the gap.} Since $P^\star$ minimizes $w$ over $\mathcal{P}_{od}$,
\begin{equation}
\Gamma = w(P) - \min_{Q \in \mathcal{P}_{od}} w(Q) = \max_{Q \in \mathcal{P}_{od}} \Big[ \lambda \big( \sigma_{P} - \sigma_{Q} \big) - \big( \mu_{Q} - \mu_{P} \big) \Big],
\label{eq:variational}
\end{equation}
where the second equality expands $w = \mu + \lambda \sigma$ in both arguments and regroups. The bracket is the value of the trade that replaces the nominal path by $Q$, namely the risk it saves minus the mean premium it costs. Taking $Q = P$ makes the bracket zero, which reproves $\Gamma \geq 0$ as asserted in \textup{(5)}. The upper bound of \textup{(8)} bounds every bracket at once, and the lower bound evaluates a single one.

\emph{Upper bound.} Let $Q$ be any $o$-$d$ path. Then $\mu_{Q} \geq \mu_{P}$ because $P$ minimizes the mean over $\mathcal{P}_{od}$, and $\sigma_{Q} \geq 0$ because it is a standard deviation. Every bracket in \eqref{eq:variational} is therefore at most $\lambda \sigma_{P}$, and so is their maximum,
\begin{equation*}
\Gamma \;\leq\; \lambda \, \sigma_{P}.
\end{equation*}
Dividing by $\mu_{P} > 0$, then applying the upper half of \textup{(7)} to $P$ and the right inequality of \eqref{eq:class-kappa},
\begin{equation*}
\frac{\Gamma}{\mu_{P}} \;\leq\; \lambda \, \mathrm{CoV}(P) \;\leq\; \lambda \, \big( \max_{e \in P} \mathrm{CoV}_e \big) \sqrt{D(P)} \;\leq\; \lambda \, \kappa_{\max} \sqrt{D(P)} .
\end{equation*}
This half uses neither the reliable optimum nor condition (3), and it holds for arbitrary edge-cost distributions. Its content is that rerouting can never save more than the risk the nominal path itself carries.

\emph{Lower bound.} Let $P'$ be a path as guaranteed by condition (3) of Definition~4.5. A maximum is at least any one of its terms, so taking $Q = P'$ in \eqref{eq:variational} and then substituting $\sigma_{P'} \leq (1 - \theta) \sigma_{P}$ and $\mu_{P'} \leq (1 + \pi) \mu_{P}$,
\begin{equation*}
\Gamma \;\geq\; \lambda \big( \sigma_{P} - \sigma_{P'} \big) - \big( \mu_{P'} - \mu_{P} \big)
\;\geq\; \lambda \, \theta \, \sigma_{P} - \pi \, \mu_{P} .
\end{equation*}
Dividing by $\mu_{P} > 0$, then applying the lower half of \textup{(7)} to $P$ and the left inequality of \eqref{eq:class-kappa}, both of which keep their direction because they are multiplied by $\lambda \theta > 0$,
\begin{equation*}
\frac{\Gamma}{\mu_{P}} \;\geq\; \lambda \, \theta \, \mathrm{CoV}(P) - \pi \;\geq\; \lambda \, \theta \, \big( \min_{e \in P} \mathrm{CoV}_e \big) \sqrt{D(P)} - \pi \;\geq\; \lambda \, \theta \, \kappa_{\min} \sqrt{D(P)} - \pi ,
\end{equation*}
which is the left-hand side of \textup{(8)}.
\end{proof}

\section{Additional Algorithms}
\label{app:algorithms}

\subsection{Labeling-Based M-SD Shortest Path Algorithm}

For the M-SD shortest path oracle, besides the MISOCP formulation, we implement an exact labeling algorithm following the classical multiobjective label-setting paradigm \citep{hansen1980bicriterion,martins1984multicriteria}. The algorithm maintains a set of Pareto-optimal labels at each node, where each label is a pair $(\mu, \sigma^2)$ of accumulated mean and accumulated variance. Labels are propagated from source to sink, pruning dominated labels. Correctness follows because the M-SD objective is strictly increasing in both coordinates, so the optimal path is Pareto-optimal in (mean, variance). The worst-case number of labels is exponential, and the practical cost is governed by the size of the Pareto frontier that the instance induces.

\begin{algorithm}[htbp]
\DontPrintSemicolon
\linespread{1.18}\selectfont
\caption{Labeling-Based M-SD Shortest Path}
\label{alg:labeling}
\KwIn{graph $G = (V, E)$, source $o$, sink $d$, means $\mu$, standard deviations $\sigma$, risk aversion $\lambda > 0$}
\KwOut{an optimal M-SD path}
$\mathrm{Labels}[o] \gets \{(0, 0)\}$,\ \ $\mathrm{Labels}[v] \gets \emptyset \;\, \forall v \neq o$\;
\While{some label can still be extended}{
  \For{each node $u$ carrying an unexpanded label}{
    \For{each outgoing edge $(u, v)$}{
      \For{each label $(\mu_{\mathrm{sum}}, \sigma^2_{\mathrm{sum}})$ at $u$}{
        add $\big(\mu_{\mathrm{sum}} + \mu_{(u,v)},\ \sigma^2_{\mathrm{sum}} + \sigma^2_{(u,v)}\big)$ to $\mathrm{Labels}[v]$\;
        remove dominated labels from $\mathrm{Labels}[v]$\;
      }
    }
  }
}
\Return the path of the label at $d$ minimizing $\mu_{\mathrm{sum}} + \lambda\sqrt{\sigma^2_{\mathrm{sum}}}$\;
\end{algorithm}

\subsection{Nominal-LCB Algorithm}

The nominal LCB algorithm ignores variance and minimizes only expected cost:

\begin{algorithm}[htbp]
\DontPrintSemicolon
\linespread{1.18}\selectfont
\caption{\textsc{Nominal-LCB}}
\label{alg:nominal-lcb}
\KwIn{graph $G = (V, E)$, source $o$, sink $d$, horizon $T$, confidence $\delta \in (0, 1)$, radius schedule $\{\beta_t\} \subseteq (0, 1]$ (default $\beta_t \equiv 1$)}
\KwOut{the final nominal path $P_T$}
$T_e, \hat{\mu}_e \gets 0 \;\, \forall e \in E$,\ \ $\iota \gets \ln(2mT/\delta)$\;
\For{$t = 1, \ldots, T$}{
  \For{$e \in E$}{
    $\lmu_e \gets \max\big\{0, \hat{\mu}_e - \beta_t \sqrt{\iota / \big(2\max\{1, T_e\}\big)}\big\}$\;
  }
  $P_t \gets \argmin_{P \in \mathcal{P}_{od}} \sum_{e \in P} \lmu_e$\;
  play $P_t$, observe $\{X_{e,t}\}_{e \in P_t}$\;
  \For{$e \in P_t$}{
    $T_e \gets T_e + 1$,\ \ $\hat{\mu}_e \gets \hat{\mu}_e + (X_{e,t} - \hat{\mu}_e)/T_e$\;
  }
}
\end{algorithm}

\subsection{Reliable $\varepsilon$-Greedy Algorithm}

Reliable $\varepsilon$-greedy is the exploration baseline of Section~6. It keeps the M-SD objective and the same exact labeling oracle as \textsc{Reliable-LCB}, and differs from it in one respect, namely that optimism is replaced by explicit randomization. In an exploitation round the algorithm plugs the current sample mean and sample standard deviation of every edge into the M-SD objective and calls the oracle, with no confidence radii added. In an exploration round it draws an independent $U(0, 1)$ weight for every edge and plays the shortest path under those weights. Drawing a path uniformly at random is not an option here, because the grid carries exponentially many $o$-$d$ paths, whereas a random-weight shortest path costs one additive shortest-path computation and still leaves every $o$-$d$ path with a positive probability of being selected. The first round always explores, as no edge has been observed yet. Unvisited edges keep their initial values $\hat{\mu}_e = \hat{\sigma}_e = 0$, so an exploitation round favors paths that still contain unobserved edges. Following the main text, we fix $\varepsilon = 0.05$, and Appendix~\ref{app:eps-grid} reports additional experiments over the value of $\varepsilon$.

\begin{algorithm}[htbp]
\DontPrintSemicolon
\linespread{1.18}\selectfont
\caption{\textsc{Reliable-$\varepsilon$-Greedy}}
\label{alg:eps-greedy}
\KwIn{graph $G = (V, E)$, source $o$, sink $d$, horizon $T$, risk aversion $\lambda > 0$, exploration rate $\varepsilon \in (0, 1)$}
\KwOut{the final reliable path $P_T$}
$T_e, \hat{\mu}_e, \hat{\sigma}_e \gets 0 \;\, \forall e \in E$\;
\For{$t = 1, \ldots, T$}{
  \eIf{$t = 1$ \KwSty{or} $\mathrm{Uniform}(0, 1) < \varepsilon$}{
    $P_t \gets$ the shortest $o$-$d$ path under edge weights drawn i.i.d.\ from $U(0, 1)$\;
  }{
    $P_t \gets \argmin_{P \in \mathcal{P}_{od}} \big\{ \sum_{e \in P} \hat{\mu}_e + \lambda \sqrt{\sum_{e \in P} \hat{\sigma}_e^2} \big\}$\;
  }
  play $P_t$, observe $\{X_{e,t}\}_{e \in P_t}$ and update $\hat{\mu}_e, \hat{\sigma}_e$ for $e \in P_t$\;
}
\end{algorithm}

\section{Proofs for the Regret Analysis}
\label{app:regret-proofs}

Throughout this section and the correlated-case proofs in Appendix~\ref{app:correlated}, we analyze the default schedule $\beta_t \equiv 1$, as required by the stated regret guarantees.
For each fixed instance with a positive gap, Appendix~\ref{app:shrinking-radii} gives bounds on expected pseudo-regret under two radius schedules: a constant factor $\beta_t\equiv b$ with $0<b<1$, and a polynomially decaying factor $\beta_t=(t+1)^{-q}$ with $q>0$.

\subsection{Proof of Lemma \ref{lem:concentration} (Concentration Event)}

\begin{lemma}[Concentration event]
\label{lem:concentration}
Define the event
\begin{equation*}
\mathcal{E} \triangleq
\bigcap_{e \in E}\bigcap_{k=1}^{T}
\left(
\big\{ |\hat{\mu}_{e,k}-\mu_e| \leq r_\mu(k) \big\}
\cap
\big\{ |\hat{\sigma}_{e,k}-\sigma_e| \leq r_\sigma(k) \big\}
\right),
\end{equation*}
where $\hat{\mu}_{e,k}$ is the sample mean and $\hat{\sigma}_{e,k}$ is the square root of the unbiased sample variance after $k$ observations of edge $e$, with $\hat{\sigma}_{e,1}=0$. Then $\Prob[\mathcal{E}] \geq 1-\delta$.
\end{lemma}

\begin{proof}
Recall that $\iota=\ln(4mT/\delta)$. For a fixed edge $e$, the successive observations collected from that edge are i.i.d. copies of $X_e$: the path at round $t$ is selected from the past, whereas the round-$t$ cost vector is independent of the past. Thus the usual fixed-sample concentration inequalities apply to $\hat{\mu}_{e,k}$ and $\hat{\sigma}_{e,k}$ for every fixed $k$. Independence across different edges is not needed for the union bound below.

\paragraph{Concentration for Means.}
For every edge $e$ and $k\geq1$, Hoeffding's inequality \citep{hoeffding1963probability} gives
\begin{equation*}
\Prob\big[|\hat{\mu}_{e,k}-\mu_e|>r_\mu(k)\big]
\leq 2\exp\left(-2k\frac{\iota}{2k}\right)
=2e^{-\iota}
=\frac{\delta}{2mT}.
\end{equation*}

\paragraph{Concentration for Standard Deviations.}
For $k\geq2$, the samples are i.i.d., so the expectation of the unbiased sample variance is $\sigma_e^2$. Combining the two one-sided bounds in Theorem~10 of \citet{maurer2009empirical} gives
\begin{equation*}
\Prob\big[|\hat{\sigma}_{e,k}-\sigma_e|>\epsilon\big]
\leq 2\exp\left(-\frac{(k-1)\epsilon^2}{2}\right).
\end{equation*}
Taking $\epsilon=r_\sigma(k)=\sqrt{2\iota/(k-1)}$ yields
\begin{equation*}
\Prob\big[|\hat{\sigma}_{e,k}-\sigma_e|>r_\sigma(k)\big]
\leq 2e^{-\iota}
=\frac{\delta}{2mT}.
\end{equation*}
For $k=1$, the algorithm sets $\hat{\sigma}_{e,1}=0$ and $r_\sigma(1)=\sqrt{2\iota}$. Since $X_e\in[0,1]$, $\sigma_e\leq1/2$. Moreover, $\iota\geq\ln 4$. Hence
\begin{equation*}
|\hat{\sigma}_{e,1}-\sigma_e|=\sigma_e\leq\frac12<\sqrt{2\iota}=r_\sigma(1),
\end{equation*}
so the standard-deviation inequality holds deterministically at $k=1$.

\paragraph{Union Bound.}
A union bound over all $m$ edges and sample counts $k=1,\ldots,T$ gives
\begin{equation*}
\Prob[\mathcal{E}^c]
\leq \sum_{e\in E}\sum_{k=1}^{T}
\left(\frac{\delta}{2mT}+\frac{\delta}{2mT}\right)
=\delta,
\end{equation*}
where the second summand is merely an upper bound at $k=1$, whose actual failure probability is zero. Therefore, $\Prob[\mathcal{E}]\geq1-\delta$.
\end{proof}

\subsection{Proof of Lemma \ref{lem:instantaneous} (Instantaneous Regret)}

\begin{lemma}[Instantaneous regret]
\label{lem:instantaneous}
Conditioned on $\mathcal{E}$, for each round $t$,
\begin{equation*}
\Delta_t \triangleq w(P_t) - w^\star \leq \big(2 + 4\sqrt{2}\lambda\big) \sum_{e \in P_t} r_\mu\big(T_{e,t-1}\big),
\end{equation*}
where $T_{e,t-1}$ is the number of times edge $e$ has been observed before round $t$.
\end{lemma}

\begin{proof}
Fix a round $t$ and condition on $\mathcal{E}$. All estimates and LCBs below are those available before round $t$. Let
\begin{equation*}
\underline{w}_t(P)
= \sum_{e\in P}\lmu_e
+\lambda\sqrt{\sum_{e\in P}\lsig_e^2}
\end{equation*}
denote the LCB objective.

We first record the coordinatewise LCB bounds. Let $k=T_{e,t-1}$. If $k\geq1$, the event $\mathcal{E}$ and the truncation $(\cdot)_+$ imply
\begin{equation*}
0\leq\lmu_e\leq\mu_e,
\qquad
0\leq\mu_e-\lmu_e\leq2r_\mu(k),
\qquad
0\leq\lsig_e\leq\sigma_e,
\qquad
0\leq\sigma_e-\lsig_e\leq2r_\sigma(k).
\end{equation*}
Indeed, for a generic parameter and estimate $x,\hat{x}\geq0$ with $|\hat{x}-x|\leq r$, the truncated lower bound $\underline{x}=(\hat{x}-r)_+$ satisfies $\underline{x}\leq x$. If $\hat{x}\geq r$, then $x-\underline{x}=x-\hat{x}+r\leq2r$. If $\hat{x}<r$, then $\underline{x}=0$ and $x\leq|x-\hat{x}|+\hat{x}\leq2r$. Applying this argument to the mean and standard deviation gives the displayed bounds.

If $k=0$, then $\hat{\mu}_e=\hat{\sigma}_e=0$ and hence $\lmu_e=\lsig_e=0$. The same four inequalities hold deterministically because $\mu_e\leq1$, $\sigma_e\leq1/2$, and, using $\iota\geq\ln4$,
\begin{equation*}
1\leq2r_\mu(0)=\sqrt{2\iota},
\qquad
\frac12\leq2r_\sigma(0)=2\sqrt{2\iota}.
\end{equation*}
Thus these coordinatewise bounds hold for every sample count used by the algorithm.

In particular, $\underline{w}_t(P)\leq w(P)$ for every path $P$. Since $P_t$ minimizes $\underline{w}_t$,
\begin{equation*}
\underline{w}_t(P_t)\leq\underline{w}_t(P^\star)\leq w(P^\star)=w^\star.
\end{equation*}
Therefore,
\begin{align*}
\Delta_t
&=w(P_t)-w^\star
\leq w(P_t)-\underline{w}_t(P_t)\\
&=\sum_{e\in P_t}(\mu_e-\lmu_e)
+\lambda\left(
\sqrt{\sum_{e\in P_t}\sigma_e^2}
-\sqrt{\sum_{e\in P_t}\lsig_e^2}
\right).
\end{align*}
By the reverse triangle inequality for the Euclidean norm and then $\|z\|_2\leq\|z\|_1$,
\begin{align*}
\sqrt{\sum_{e\in P_t}\sigma_e^2}
-\sqrt{\sum_{e\in P_t}\lsig_e^2}
&\leq \sqrt{\sum_{e\in P_t}(\sigma_e-\lsig_e)^2}\\
&\leq \sum_{e\in P_t}(\sigma_e-\lsig_e)
\leq 2\sum_{e\in P_t}r_\sigma(T_{e,t-1}).
\end{align*}
Finally, the definitions in \textup{(9)} give
\begin{equation*}
\frac{r_\sigma(k)}{r_\mu(k)}
=\begin{cases}
2, & k\in\{0,1\},\\[2pt]
2\sqrt{k/(k-1)}, & k\geq2,
\end{cases}
\leq2\sqrt{2}.
\end{equation*}
Combining this relation with the coordinatewise bounds yields
\begin{equation*}
\Delta_t
\leq 2\sum_{e\in P_t}r_\mu(T_{e,t-1})
+\lambda\,2\sum_{e\in P_t}r_\sigma(T_{e,t-1})
\leq \big(2+4\sqrt{2}\lambda\big)
\sum_{e\in P_t}r_\mu(T_{e,t-1}).
\end{equation*}
\end{proof}

\subsection{Proof of Lemma \ref{lem:sum-radii} (Sum of Radii)}

The following bound on a partial sum of confidence radii is used by both regret proofs. It depends only on the radii \textup{(9)} and not on the instance or the algorithm.

\begin{lemma}[Sum of radii]
\label{lem:sum-radii}
For every integer $n \geq 0$,
\begin{equation*}
\sum_{k=0}^{n-1} r_\mu(k) \leq \sqrt{2n\iota}.
\end{equation*}
\end{lemma}

\begin{proof}
For $n=0$, the sum is empty and both sides are zero. For $n=1$, the claim reads $r_\mu(0)=\sqrt{\iota/2}\leq\sqrt{2\iota}$. Now let $n\geq2$. Since $r_\mu(k)=\sqrt{\iota/(2k)}$ for $k\geq1$,
\begin{equation*}
\sum_{k=1}^{n-1}k^{-1/2}
\leq 1+\int_1^{n-1}x^{-1/2}\,dx
=2\sqrt{n-1}-1.
\end{equation*}
Adding the $k=0$ term gives
\begin{equation*}
\sum_{k=0}^{n-1}r_\mu(k)
\leq \sqrt{\frac{\iota}{2}}\big(1+2\sqrt{n-1}-1\big)
=\sqrt{2\iota}\sqrt{n-1}
\leq\sqrt{2n\iota}.
\end{equation*}
\end{proof}

\subsection{Proof of Theorem 5.1 (Gap-Independent Regret)}

\begin{proof}
Condition on $\mathcal{E}$. By Lemma~\ref{lem:instantaneous}:
\begin{equation*}
\Reg(T) = \sum_{t=1}^{T} \Delta_t \leq \big(2 + 4\sqrt{2}\lambda\big) \sum_{t=1}^{T} \sum_{e \in P_t} r_\mu\big(T_{e,t-1}\big).
\end{equation*}
Swapping the order of summation:
\begin{equation*}
\sum_{t=1}^{T} \sum_{e \in P_t} r_\mu\big(T_{e,t-1}\big) = \sum_{e \in E} \sum_{k=0}^{N_e(T)-1} r_\mu(k),
\end{equation*}
where $N_e(T)$ is the number of times edge $e$ is traversed. By Lemma~\ref{lem:sum-radii},
\begin{equation*}
\sum_{e \in E} \sum_{k=0}^{N_e(T)-1} r_\mu(k) \leq \sum_{e \in E} \sqrt{2 N_e(T) \iota} = \sqrt{2\iota} \sum_{e \in E} \sqrt{N_e(T)}.
\end{equation*}
By Cauchy-Schwarz:
\begin{equation*}
\sum_{e \in E} \sqrt{N_e(T)} \leq \sqrt{m \sum_{e \in E} N_e(T)} = \sqrt{m \sum_{t=1}^{T} |P_t|} \leq \sqrt{mLT}.
\end{equation*}
Therefore:
\begin{equation*}
\Reg(T) \leq \big(2 + 4\sqrt{2}\lambda\big)\sqrt{2\iota} \cdot \sqrt{mLT} = \big(2\sqrt{2} + 8\lambda\big)\sqrt{mLT\iota}.
\end{equation*}
Since $\Prob[\mathcal{E}]\geq1-\delta$ by Lemma~\ref{lem:concentration}, the displayed bound holds with the probability stated in the theorem. Hence, $\Reg(T) = \widetilde{\mathcal{O}}\big((1+\lambda)\sqrt{mLT}\big)$.
\end{proof}

\subsection{Proof of Theorem 5.2 (Gap-Dependent Regret)}

\begin{proof}
Let $C = 2 + 4\sqrt{2}\lambda$. On event $\mathcal{E}$, whenever a suboptimal path $P_t \neq P^\star$ is chosen, by Lemma~\ref{lem:instantaneous}:
\begin{equation*}
\Delta_{\min} \leq \Delta_t \leq C \sum_{e \in P_t} r_\mu\big(T_{e,t-1}\big).
\end{equation*}
Fix the threshold
\begin{equation*}
N_0 = \left\lceil \frac{2 C^2 L^2 \iota}{\Delta_{\min}^2} \right\rceil.
\end{equation*}
Then $C L\,r_\mu(N_0)\leq\Delta_{\min}/2$. In any suboptimal round, split the edges of $P_t$ according to whether $T_{e,t-1}\geq N_0$. Since $r_\mu$ is nonincreasing and $|P_t|\leq L$, the edges at or above the threshold contribute at most
\begin{equation*}
C L\,r_\mu(N_0)\leq\frac{\Delta_{\min}}{2}\leq\frac{\Delta_t}{2}
\end{equation*}
to the right-hand side of the preceding instantaneous-regret bound. Therefore, the edges below the threshold satisfy
\begin{equation*}
\Delta_t \leq 2 C \!\!\sum_{e \in P_t \,:\, T_{e,t-1} < N_0}\!\! r_\mu\big(T_{e,t-1}\big).
\end{equation*}
Fix an edge $e$. Its counter increases by one whenever it is traversed. Hence, across the rounds in which $e$ appears in the last sum, the values $T_{e,t-1}$ are distinct elements of $\{0,1,\ldots,N_0-1\}$. Summing over the suboptimal rounds and grouping by edge gives
\begin{equation*}
\Reg(T)
\leq 2 C \sum_{e \in E}\sum_{k=0}^{N_0-1}r_\mu(k)
\leq 2 C m\sqrt{2N_0\iota},
\end{equation*}
where the second inequality is Lemma~\ref{lem:sum-radii}. Since
$N_0\leq2C^2L^2\iota/\Delta_{\min}^2+1$,
\begin{equation*}
\Reg(T)
\leq \frac{4C^2mL\iota}{\Delta_{\min}}
+2\sqrt{2}\,C m\sqrt{\iota}.
\end{equation*}
If no suboptimal path is selected, then $\Reg(T)=0$ and the claim is immediate. Otherwise, applying the instantaneous-regret bound to any selected suboptimal path and using $r_\mu(k)\leq r_\mu(0)$ gives
\begin{equation*}
\Delta_{\min}
\leq C L\,r_\mu(0)
= C L\sqrt{\frac{\iota}{2}}.
\end{equation*}
This inequality implies that the second term in the preceding display is at most one half of the first. Consequently,
\begin{equation*}
\Reg(T)\leq \frac{6C^2mL\iota}{\Delta_{\min}}
= \frac{6\big(2+4\sqrt{2}\lambda\big)^2mL\iota}{\Delta_{\min}}.
\end{equation*}
Since $\Prob[\mathcal{E}]\geq1-\delta$, this proves
$\Reg(T)=\mathcal{O}\big((1+\lambda)^2mL\iota/\Delta_{\min}\big)$ with the stated probability.
\end{proof}

\section{The Correlated Case}
\label{app:correlated}

This appendix contains the complete correlated setting, algorithm, and analysis summarized in the main text.

\subsection{Setting}

Edge costs have a known correlation matrix $R \in \R^{m \times m}$, where $R_{ef}$ is the correlation between edges $e$ and $f$, and the risk of a path is given by \textup{(2)}.

\begin{assumption}[Nonnegative path correlations]
\label{asm:nonneg}
For every $o$-$d$ path $P \in \mathcal{P}_{od}$, the submatrix $R_P$ has nonnegative off-diagonal entries.
\end{assumption}

This assumption ensures that the map $z \mapsto \|z\|_{R_P}$ is monotone in each coordinate on the nonnegative orthant, which is crucial for the analysis.

\subsection{Correlated-Reliable-LCB}

The algorithm structure is identical to Algorithm~1, but the LCB on the standard deviation term is constructed at the path level. Define
\begin{equation}
\LCB_\sigma(P) \triangleq \big\| (\hat{\sigma} - r_{\sigma,P})_+ \big\|_{R_P},
\label{eq:corr-lcb}
\end{equation}
where $r_{\sigma,P} = (r_\sigma(T_e))_{e \in P}$ and $(z)_+ = \max\{z, 0\}$ coordinatewise.

\paragraph{Oracle Formulation.}
The correlated oracle is a MISOCP:
\begin{align}
\min_{x, w, \tau} \quad & \sum_{e \in E} \mu_e x_e + \lambda \tau \label{eq:corr-obj} \\
\text{s.t.} \quad & w_e = \sigma_e x_e, \quad \forall e \in E, \label{eq:corr-w} \\
& \|Cw\|_2 \leq \tau, \label{eq:corr-cone} \\
& \text{(flow constraints as in \textup{(15)})}, \label{eq:corr-flow} \\
& x_e \in \{0, 1\}, \quad \forall e \in E, \quad \tau \geq 0, \label{eq:corr-int}
\end{align}
where $C$ is a factor of the correlation matrix satisfying $C^\top C = R$ (e.g., its Cholesky factor). Indeed, $\|Cw\|_2^2 = w^\top R\, w = x^\top \Sigma\, x$ with $\Sigma = \mathrm{diag}(\sigma) \cdot R \cdot \mathrm{diag}(\sigma)$, so the cone constraint captures exactly the path variance.

\subsection{Regret Bounds}

\begin{lemma}[Triangle inequality for the seminorm]
\label{lem:seminorm}
For any correlation matrix $R_P$ and vectors $u, v \in \R^{|P|}$,
\begin{equation*}
\big| \|u\|_{R_P} - \|v\|_{R_P} \big| \leq \|u - v\|_{R_P} \leq \|u - v\|_1.
\end{equation*}
\end{lemma}

This lemma allows us to bound the difference in correlated standard deviations using the $\ell_1$ norm of estimation errors.

\begin{theorem}[Gap-independent regret with correlations]
\label{thm:corr-regret}
Under Assumption~\ref{asm:nonneg}, with probability at least $1 - \delta$,
\begin{equation*}
\Reg(T) \leq \big(2\sqrt{2} + 8\lambda\big)\sqrt{mLT \cdot \iota}.
\end{equation*}
Hence, $\Reg(T) = \widetilde{\mathcal{O}}\big((1+\lambda)\sqrt{mLT}\big)$.
\end{theorem}

The constant coincides with the independent case, since both analyses charge each edge at most twice its radius, and the path-level seminorm is converted at the same $\ell_1$ rate.

\begin{theorem}[Gap-dependent regret with correlations]
\label{thm:corr-gap-dependent}
Let $\Delta_{\min} = \min_{P \neq P^\star} \big(w(P) - w^\star\big) > 0$, where $w$ is the correlated risk of \textup{(2)}. Under Assumption~\ref{asm:nonneg}, with probability at least $1 - \delta$,
\begin{equation*}
\Reg(T) = \mathcal{O}\left( \frac{(1 + \lambda)^2 m L \iota}{\Delta_{\min}} \right),
\end{equation*}
where $\iota = \ln(4mT/\delta)$.
\end{theorem}

A positive gap therefore replaces the $\sqrt{T}$ rate of Theorem~\ref{thm:corr-regret} by a bound that is logarithmic in $T$, with the same constant as the independent case of Theorem~5.2, because the correlated analysis reaches the same per-round inequality and the counting argument that follows it never refers to $R$.
For fixed positive-gap instances satisfying Assumption~\ref{asm:nonneg}, the bounds in Appendix~\ref{app:shrinking-radii} for constant and polynomially decaying radius schedules also apply to \textsc{Correlated-Reliable-LCB} when it uses the true correlation matrix.

\subsection{Proofs}

\begin{proof}[Proof of Lemma \ref{lem:seminorm}]
Since $R_P \succeq 0$, there exists $A$ with $R_P = A^\top A$. Thus $\|z\|_{R_P} = \|Az\|_2$.

By the triangle inequality for the $\ell_2$ norm:
\begin{equation*}
\big| \|Au\|_2 - \|Av\|_2 \big| \leq \|A(u - v)\|_2 = \|u - v\|_{R_P}.
\end{equation*}
For the $\ell_1$ bound, note that for a correlation matrix, $|R_{ij}| \leq 1$. Thus:
\begin{equation*}
z^\top R_P z = \sum_i z_i^2 + 2\sum_{i < j} R_{ij} z_i z_j \leq \sum_i z_i^2 + 2\sum_{i < j} |z_i||z_j| = \left( \sum_i |z_i| \right)^2.
\end{equation*}
Taking square roots: $\|z\|_{R_P} \leq \|z\|_1$.
\end{proof}

\begin{proof}[Proof of Theorem \ref{thm:corr-regret}]
Condition on $\mathcal{E}$ and fix a round $t$. For each edge, define
\begin{equation*}
v_{e,t}=\big(\hat{\sigma}_{e,T_{e,t-1}}-r_\sigma(T_{e,t-1})\big)_+,
\end{equation*}
and, for a path $P$, let $v_{P,t}=(v_{e,t})_{e\in P}$ and
\begin{equation*}
\underline{w}_t(P)
=\sum_{e\in P}\lmu_e+\lambda\|v_{P,t}\|_{R_P}.
\end{equation*}
The coordinatewise argument in the proof of Lemma~\ref{lem:instantaneous}, including its deterministic treatment of unobserved edges, gives
\begin{equation*}
0\leq\lmu_e\leq\mu_e,
\qquad
\mu_e-\lmu_e\leq2r_\mu(T_{e,t-1}),
\qquad
0\leq v_{e,t}\leq\sigma_e,
\qquad
\sigma_e-v_{e,t}\leq2r_\sigma(T_{e,t-1}).
\end{equation*}
Under Assumption~\ref{asm:nonneg}, the off-diagonal entries of $R_P$ are nonnegative, and its diagonal entries equal one, hence every entry of $R_P$ is nonnegative. Therefore, whenever $0\leq u\leq v$ coordinatewise,
\begin{equation*}
\|v\|_{R_P}^2-\|u\|_{R_P}^2
=(v-u)^\top R_P(v+u)\geq0.
\end{equation*}
Applying this with $u=v_{P,t}$ and $v=\sigma_P$ shows that $\|v_{P,t}\|_{R_P}\leq\|\sigma_P\|_{R_P}$. Thus $\underline{w}_t(P)\leq w(P)$ for every path $P$. Since the algorithm minimizes $\underline{w}_t$,
\begin{equation*}
\underline{w}_t(P_t)
\leq\underline{w}_t(P^\star)
\leq w(P^\star)=w^\star.
\end{equation*}
It follows that
\begin{align*}
\Delta_t
&\leq w(P_t)-\underline{w}_t(P_t)\\
&=\sum_{e\in P_t}(\mu_e-\lmu_e)
+\lambda\left(\|\sigma_{P_t}\|_{R_{P_t}}-\|v_{P_t,t}\|_{R_{P_t}}\right).
\end{align*}
By Lemma~\ref{lem:seminorm} and the displayed coordinatewise bounds,
\begin{align*}
\|\sigma_{P_t}\|_{R_{P_t}}-\|v_{P_t,t}\|_{R_{P_t}}
&\leq\|\sigma_{P_t}-v_{P_t,t}\|_{R_{P_t}}\\
&\leq\|\sigma_{P_t}-v_{P_t,t}\|_1\\
&\leq2\sum_{e\in P_t}r_\sigma(T_{e,t-1})\\
&\leq4\sqrt{2}\sum_{e\in P_t}r_\mu(T_{e,t-1}),
\end{align*}
where the last inequality uses the radius ratio established in the proof of Lemma~\ref{lem:instantaneous}. The mean bound above therefore gives
\begin{equation*}
\Delta_t
\leq\big(2+4\sqrt{2}\lambda\big)
\sum_{e\in P_t}r_\mu(T_{e,t-1}).
\end{equation*}
The summation argument in the proof of Theorem~5.1 now applies without change and yields
\begin{equation*}
\Reg(T)\leq\big(2\sqrt{2}+8\lambda\big)\sqrt{mLT\iota}.
\end{equation*}
Since $\Prob[\mathcal{E}]\geq1-\delta$, the bound holds with the stated probability, and the claimed order follows.
\end{proof}

\begin{proof}[Proof of Theorem \ref{thm:corr-gap-dependent}]
Condition on $\mathcal{E}$ and set $C=2+4\sqrt{2}\lambda$. The proof of Theorem~\ref{thm:corr-regret} establishes
\begin{equation*}
\Delta_t\leq C\sum_{e\in P_t}r_\mu(T_{e,t-1})
\end{equation*}
for every round. This is exactly the per-round inequality used in the proof of Theorem~5.2. The remainder of that proof uses only the bound $|P_t|\leq L$, the monotonicity and definition of $r_\mu$, and the positive gap $\Delta_{\min}$. It does not use independence across edges or any property of $R$. Therefore, the same threshold argument gives
\begin{equation*}
\Reg(T)
\leq\frac{6C^2mL\iota}{\Delta_{\min}}
=\frac{6\big(2+4\sqrt{2}\lambda\big)^2mL\iota}{\Delta_{\min}}.
\end{equation*}
Since $\Prob[\mathcal{E}]\geq1-\delta$, this proves the stated high-probability order bound.
\end{proof}

\section{Experimental Parameters and Implementation Details}
\label{app:exp-details}
\begin{table}[htbp!]
\centering
\caption{Instance and algorithm parameters.}
\label{tab:params}
\small
\begin{tabular}{llc}
\toprule
\textbf{Parameter} & \textbf{Description} & \textbf{Value} \\
\midrule
\multicolumn{3}{@{}l}{\emph{Core parameters}} \\
$N$ & Grid side & 15 \\
$K$ & Scattered risk cells & 15 \\
$\delta_m$ & Risky-edge discount & $U[0.08, 0.11]$ \\
$\sigma_{\mathrm{risky}}$ & Two-band mixture & $0.3 \, U[0.03, 0.05]$ \\
& & $+\, 0.7 \, U[0.18, 0.25]$ \\
$\alpha$ & CVaR level & 0.05 \\
$\lambda$ & M-SD coefficient $k(\alpha)$ & 2.063 \\
$T$ & Learning rounds & 1000 \\
$\delta$ & Confidence level & 0.05 \\
\midrule
\multicolumn{3}{@{}l}{\emph{Implementation details}} \\
$\beta_t$ & Radius scheduler & $(t+1)^{-1}$ \\
$N_{\mathrm{run}}$ & Number of random runs & 20 \\
$\mu_{\mathrm{bg}}$ & Background mean on corridor & 0.15 \\
$g$ & Off-corridor mean slope & 0.10 \\
$\sigma_{\mathrm{bg}}$ & Background std & 0.015 \\
$\epsilon_{\mathrm{jit}}$ & Tie-breaking jitter & $U[0, 0.002]$ \\
$\mu_{\mathrm{cap}}$ & Background mean cap & 0.90 \\
$\mu_{\min}$ & Risky-edge mean floor & 0.02 \\
$N_{\mathrm{ref}}$ & MC samples (ground truth) & $2 \times 10^5$ \\
$N_{\mathrm{crv}}$ & MC samples (curves) & $2 \times 10^4$ \\
\bottomrule
\end{tabular}
\end{table}

Table~\ref{tab:params} lists all instance and algorithm constants. The pair $(\delta_m, \sigma_{\mathrm{risky}})$ is resampled jointly until the risky edge satisfies both $\mu > \mu_{\min}$ and the Beta feasibility condition $\sigma^2 < \mu(1 - \mu)$.

Beyond the settings already stated in the main text, the remaining implementation-details constants are fixed once and not tuned. The off-corridor mean slope $g = 0.10$ controls how steeply an edge's mean grows with the average Manhattan distance of its endpoints from the corridor. It is large enough that leaving and re-entering the corridor never pays, so the corridor stays the backbone and decoys never lie on an optimum. The background-mean cap $\mu_{\mathrm{cap}} = 0.90$ bounds this linear growth from above, keeping distant edges below mean one so they remain valid Beta parameters. The tie-breaking jitter $\epsilon_{\mathrm{jit}} \sim U[0, 0.002]$, added to every background-edge mean, ensures that the mean-optimal and M-SD-optimal paths are unique, so the hit-rate metric is well defined. Finally, the ground-truth CVaR of a fixed path is estimated from $N_{\mathrm{ref}} = 2 \times 10^5$ Monte Carlo samples (used for the reference optima and CVaR gaps), while the per-round CVaR curves, which are evaluated far more often, use a lighter budget of $N_{\mathrm{crv}} = 2 \times 10^4$ samples.

All experiments were run on a MacBook Pro with an Apple M4 Pro chip (12 cores: 8 performance and 4 efficiency) and 48\,GB of unified memory. The implementation uses Python~3.12.13 with NumPy~2.5.1, SciPy~1.18.0, and NetworkX~3.6.1, and calls Gurobi~13.0.2 (via \texttt{gurobipy}) for the correlated MISOCP oracle.

\subsection{Correlated Instance Calibration}
\label{app:norta}

The correlated instances of Section~6 fix Beta marginals on every edge and a target equicorrelation $\rho$ across the risky group, and draw the joint cost vector each round from a Gaussian copula. A Gaussian copula is parametrized by a \emph{latent} correlation matrix $P$ on the underlying normals, not by the \emph{cost-level} correlation $R$ that the Beta marginals realize. The two differ because the marginals are non-Gaussian. Mapping a prescribed cost-level correlation back to the latent $P$ that induces it is the NORTA (Normal-To-Anything) problem \citep{cario1997modeling}, which we solve pairwise and then repair for joint feasibility, as summarized in Algorithm~\ref{alg:norta}.

The building block is a per-pair correlation transform. For two edges $e, f$ with Beta marginals $F_e, F_f$, define
\begin{equation}
h_{ef}(p) \triangleq \mathrm{corr}\Big( F_e^{-1}\big(\Phi(Z_e)\big),\ F_f^{-1}\big(\Phi(Z_f)\big) \Big),
\qquad \mathrm{corr}(Z_e, Z_f) = p,
\label{eq:corr-transform}
\end{equation}
the cost-level Pearson correlation induced by a latent correlation $p$ between the standard normals $(Z_e, Z_f)$. This map is continuous and nondecreasing on $[0, 1]$ with $h_{ef}(0) = 0$, and we evaluate it by two-dimensional Gauss--Hermite quadrature with $64$ nodes per dimension.

For each risky pair we recover the latent value $p$ solving $h_{ef}(p) = \rho$ by a one-dimensional root find (Brent's method, tolerance $10^{-8}$). Because non-Gaussian marginals cannot attain unit correlation, each pair has a Fr\'echet--Hoeffding ceiling $c_{ef} = h_{ef}(1^-)$. When $\rho$ exceeds this ceiling we clamp the pair to it, setting its effective target to $T_{ef} = \min\{\rho, c_{ef}\}$, which keeps every $(\text{seed}, \rho)$ configuration feasible.

Solving the pairs independently does not guarantee that the assembled latent matrix $P$ is positive semidefinite, and at high $\rho$ it often is not. We restore feasibility with Higham's alternating projection onto the intersection of the PSD cone and the unit-diagonal matrices \citep{higham2002computing}, and factor the result as $P = L L^\top$ by eigendecomposition, which, unlike Cholesky, handles the PSD boundary that the projection lands on. The factor $L$ drives the copula sampler.

Because clamping and projection can shift the realized correlation slightly off the uniform target, we take as the instance's ground truth the cost-level matrix that the copula actually realizes, $\widehat{R}_{ef} = h_{ef}(P_{ef})$, recomputed from the projected latent matrix. Both the sampler and \textsc{Correlated-Reliable-LCB} use this $\widehat{R}$, and we report its maximum off-diagonal deviation from the target, $\max_{e \neq f} \lvert \widehat{R}_{ef} - T_{ef} \rvert$, as the residual calibration error.

\begin{algorithm}[htbp]
\DontPrintSemicolon
\linespread{1.18}\selectfont
\caption{Correlated Instance Calibration (NORTA with clamping and PSD repair)}
\label{alg:norta}
\KwIn{risky group $\{e_1, \ldots, e_g\}$ with Beta marginals $\{F_{e_i}\}$, target equicorrelation $\rho$}
\KwOut{latent factor $L$ for the copula sampler, realized cost-level matrix $\widehat{R}$}
$P \gets I_g$,\ \ $T \gets \rho(\mathbf{1}\mathbf{1}^\top - I_g) + I_g$\;
\For{each pair $i < j$}{
  $c_{ij} \gets h_{e_i e_j}(1^-)$ \tcp*{Fr\'echet ceiling}
  \eIf{$\rho \leq c_{ij}$}{
    $P_{ij} \gets P_{ji} \gets$ root of $h_{e_i e_j}(p) = \rho$ in $[0, 1]$\;
  }{
    $P_{ij} \gets P_{ji} \gets 1^-$,\ \ $T_{ij} \gets T_{ji} \gets c_{ij}$ \tcp*{clamp}
  }
}
\If{$\lambda_{\min}(P) < 0$}{
  $P \gets$ Higham alternating projection of $P$ onto $\{\text{PSD}\} \cap \{\text{unit diagonal}\}$\;
}
$L \gets$ eigendecomposition factor with $L L^\top = P$\;
$\widehat{R}_{ij} \gets h_{e_i e_j}(P_{ij})$ for all $i, j$ \tcp*{forward-computed ground truth}
\Return $L$, $\widehat{R}$\;
\end{algorithm}

The costs on a path are then drawn jointly each round by correlating a standard-normal panel through $L$ and pushing it through the marginal inverses, $X_e = F_e^{-1}(\Phi(\cdot))$. The panel is pre-drawn from a seed independent of $\rho$, so the marginals are frozen across the $\rho$ scan and every algorithm replays the same common-random-numbers table, making both the cross-algorithm comparison and the $\rho$ sweep paired.

\section{Additional Numerical Results}
\label{app:experiments}

Unless stated otherwise, every experiment in this section uses the parameters of Table~\ref{tab:params}. The \emph{hit rate} of a run is the fraction of the final $10\%$ of its rounds in which the algorithm plays the optimum of its own objective, that is $P^\star$ for the reliable algorithms and $P^{\mathrm{nom}}$ for \textsc{Nominal-LCB}, and the \emph{minimum hit rate} of a batch, written Min hit below, is the smallest hit rate attained by any of its instances. A run is called \emph{locked} when its hit rate falls below $50\%$, meaning it has settled on some other path instead.

Two quantities recur below and are fixed here, the first being the M-SD reliability gap $\Gamma$ of \textup{(5)}, reported relative to the reliable side as $\Gamma / w^\star$, the normalization already used for the regret curves. The second is its CVaR counterpart, the \emph{relative CVaR gap}
\begin{equation}
\Gamma_\alpha \triangleq \frac{\CVaR_\alpha(P^{\mathrm{nom}}) - \CVaR_\alpha(P^\star)}{\CVaR_\alpha(P^\star)},
\label{eq:relcvargap}
\end{equation}
writing $\CVaR_\alpha(P)$ for the CVaR of the total cost of path $P$, normalized as the CVaR curves are. The two differ only in the risk measure they are read in, each divided by the reliable side's own value in that measure.

We report each of them in two versions, of which the \emph{ground-truth} version evaluates the gap at the exact optima of Section~4, and states what the instance offers. The \emph{at-convergence} version evaluates it instead at the paths the algorithms settle on, abusing the notation so that $P^{\mathrm{nom}}$ and $P^\star$ stand for whatever \textsc{Nominal-LCB} and \textsc{Reliable-LCB} converge to over the final $10\%$ of the horizon, and states what the algorithms deliver.

\subsection{Convergence}
\label{app:convergence}

\textsc{Reliable-LCB} takes a radius schedule $\beta_t$, and the guarantees of Section~5.2 are proved for its default value $\beta_t \equiv 1$. This subsection first confirms that the algorithm converges under those theoretical radii, and then measures what the decay power $q$ changes.

\begin{figure}[htbp!]
\centering
\includegraphics[width=\textwidth]{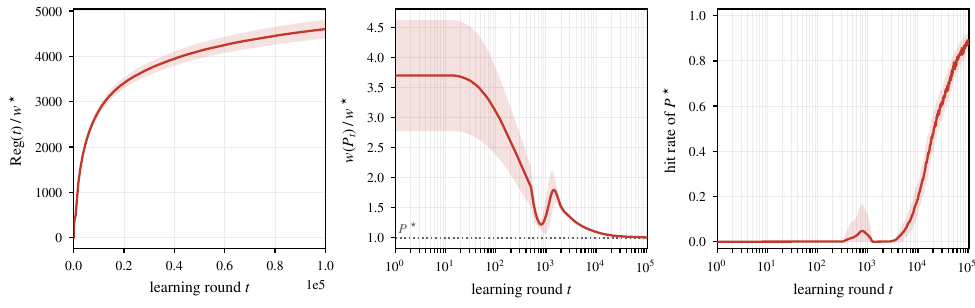}
\caption{\textsc{Reliable-LCB} under the theoretical radii $\beta_t \equiv 1$, over $T = 10^5$ rounds. Left: cumulative pseudo-regret on a linear axis. Center: true M-SD cost of the played path relative to the reliable optimum. Right: hit rate on the reliable optimum. The center and right panels use a logarithmic horizontal axis. Each curve is a mean over the 20 instances, smoothed by a 500-round moving average, and is drawn with a band of one standard deviation.}
\label{fig:beta-const}
\end{figure}

\paragraph{The theoretical radii.}
Figure~\ref{fig:beta-const} runs $\beta_t \equiv 1$ out to $T = 10^5$, and under exactly the radii the analysis prescribes the algorithm behaves as the theory says it should. Cumulative regret is visibly concave, consistent with the $\sqrt{T}$ rate of Theorem~5.1 and with the checkpoints of Table~\ref{tab:beta-const}, the M-SD cost of the played path descends onto $P^\star$, and the hit rate rises steadily, approaching $0.9$ by $10^5$. The last of these lags the other two: at $T = 1000$ the played path already costs about $1.36\,w^\star$ while the hit rate is still near zero, so the learner reaches good paths well before it commits to one. The schedule is therefore not needed for the guarantee to hold, and what it buys is speed rather than correctness. The untouched radii need on the order of $10^4$ rounds before the played path begins to settle and two to three times that before it holds $P^\star$ on most rounds, ten to thirty times the $T = 1000$ horizon of the main text, which is why every other experiment in this appendix uses a schedule.

\begin{table}[htbp!]
\centering
\caption{Cumulative regret of \textsc{Reliable-LCB} under $\beta_t \equiv 1$ as the horizon grows. Columns are checkpoints of a single run rather than separate runs, and $\Reg(T)/w^\star$ is the regret accumulated up to each of them. Entries are means over the 20 instances. The hit rate at these horizons is read from the right panel of Figure~\ref{fig:beta-const}.}
\label{tab:beta-const}
\vspace{0.6em}
\small
\begin{tabular}{lccccc}
\toprule
$T$ & $10^3$ & $3 \times 10^3$ & $10^4$ & $3 \times 10^4$ & $10^5$ \\
\midrule
$\Reg(T)/w^\star$ & $609.2$ & $1638.3$ & $2800.6$ & $3724.7$ & $4599.7$ \\
\bottomrule
\end{tabular}
\end{table}

\paragraph{The radius schedule $\beta_t$.}
The polynomial radius schedule $\beta_t = (t+1)^{-q}$ multiplies both base radii in \textup{(9)}. A larger $q$ makes this factor decay faster, reducing the incentive to explore under-sampled edges. The high-probability bounds in Section~5.2 use the default schedule $\beta_t\equiv1$ ($q=0$). For $q>0$, Theorem~\ref{thm:polynomial-decay} gives a weaker bound on expected pseudo-regret for each fixed positive-gap instance. Table~\ref{tab:beta-grid} shows the trade-off at $T=1000$.

\begin{table}[htbp!]
\centering
\caption{Sensitivity to the decay power $q$ of the radius schedule $\beta_t = (t+1)^{-q}$. Entries are means $\pm$ one standard deviation over the 20 instances, and Locked is the number of locked runs among them.}
\label{tab:beta-grid}
\vspace{0.6em}
\small
\begin{tabular}{lcccc}
\toprule
$q$ & $\Reg(T)/w^\star$ & Hit rate (\%) & Min hit (\%) & Locked \\
\midrule
$0.25$ & $199.1 \pm 13.8$ & $83.3$ & $71.0$ & 0/20 \\
$0.50$ & $82.7 \pm 8.8$ & $99.3$ & $98.0$ & 0/20 \\
$0.75$ & $52.9 \pm 5.6$ & $99.9$ & $99.0$ & 0/20 \\
$1.00$ & $41.4 \pm 4.5$ & $100.0$ & $100.0$ & 0/20 \\
$1.25$ & $34.6 \pm 2.6$ & $100.0$ & $100.0$ & 0/20 \\
$1.50$ & $33.4 \pm 7.0$ & $90.0$ & $0.0$ & 2/20 \\
$1.75$ & $33.2 \pm 7.0$ & $85.0$ & $0.0$ & 3/20 \\
\bottomrule
\end{tabular}
\end{table}

At the low end the radii shrink too slowly to settle within the horizon, and the regret stays high: $199.1$ at $q = 0.25$, six times that of the best row, with a hit rate of $83.3\%$ and a worst instance at $71\%$. This is the behavior of Figure~\ref{fig:beta-const}, merely less extreme.

At $T=1000$, increasing $q$ from $1.25$ to $1.75$ lowers mean normalized cumulative pseudo-regret only from $34.6$ to $33.2$. In contrast, the number of locked runs rises from 0 out of 20 at $q=1.25$ to 2 at $q=1.5$ and 3 at $q=1.75$. Since a hit requires selecting $P^\star$ exactly, a run can have a low hit rate even if it selects near-optimal paths. This finite-horizon lock-in is consistent with Theorem~\ref{thm:polynomial-decay} in Appendix~\ref{app:shrinking-radii}, which gives a sublinear bound in $T$ on expected cumulative pseudo-regret for each fixed $q>0$ and each fixed instance with a positive gap.

Convergence is uniform across the tabulated powers from $0.5$ to $1.25$, with no locked run and a minimum hit rate of at least $98\%$, and the intermediate powers $0.3$, $0.4$, $0.6$ to $0.9$, and $1.2$ lock on no instance either. The main text uses $q = 1$, which lies inside that window.

\begin{figure}[htbp!]
\centering
\includegraphics[width=\textwidth]{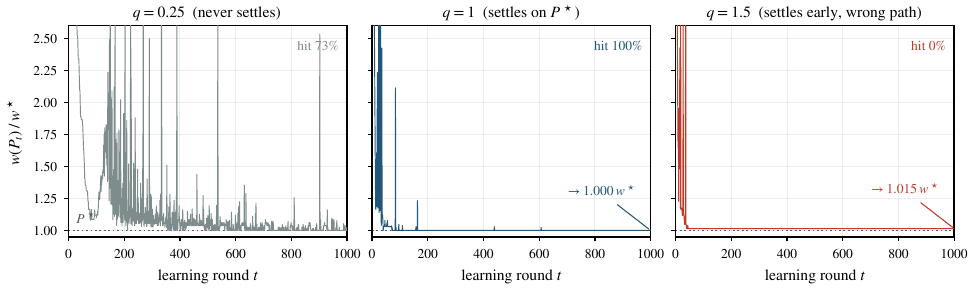}
\caption{Per-round M-SD cost of the played path at three decay powers on one instance, chosen because it exhibits all three regimes, without smoothing. The dotted line marks the reliable optimum. Each panel is annotated with its final-phase hit rate and, for the runs that converge, with the value of $w(P_t)/w^\star$ at which they converge.}
\label{fig:beta-trace}
\end{figure}

Figure~\ref{fig:beta-trace} shows the three regimes unsmoothed, on an instance chosen because it exhibits all three. At $q = 0.25$ the run is still switching paths in the final hundred rounds. At $q = 1$ the switching stops and the run holds $P^\star$, and at $q = 1.5$ it stops earlier still but on a path costing $1.015\,w^\star$. The last two are indistinguishable in shape and differ only in the level they settle at.

\subsection{Comparison with Reliable $\varepsilon$-Greedy}
\label{app:eps-grid}

Optimism is not the only way to explore, so we tune the reliable $\varepsilon$-greedy baseline of Section~6 over its own schedule as thoroughly as we tuned $q$ above. We sweep the constant rates from $\varepsilon = 0.01$ to $0.10$ in steps of $0.01$, plus $\varepsilon = 0.2$ and the decaying rates $\varepsilon / \sqrt{t}$, of which Table~\ref{tab:eps-grid} lists representative values.

\begin{table}[htbp!]
\centering
\caption{The $\varepsilon$-greedy schedule grid. Entries are means $\pm$ one standard deviation over the 20 instances, and the last row restates \textsc{Reliable-LCB} under the schedule of the main text, taken from Table~\ref{tab:beta-grid}, for reference. The best value in each column is in bold.}
\label{tab:eps-grid}
\vspace{0.6em}
\small
\begin{tabular}{lcccc}
\toprule
Schedule & $\Reg(T)/w^\star$ & Hit rate (\%) & Min hit (\%) & Locked \\
\midrule
$\varepsilon = 0.01$ & $37.3 \pm 9.5$ & $84.0 \pm 35.3$ & $0.0$ & 3/20 \\
$\varepsilon = 0.05$ & $93.1 \pm 19.8$ & $90.1 \pm 20.7$ & $0.0$ & 1/20 \\
$\varepsilon = 0.10$ & $155.5 \pm 28.0$ & $90.3 \pm 2.7$ & $85.0$ & \textbf{0/20} \\
$\varepsilon = 0.20$ & $295.7 \pm 54.1$ & $76.1 \pm 8.5$ & $47.0$ & 1/20 \\
\midrule
$0.05/\sqrt{t}$ & $\mathbf{27.6} \pm 7.8$ & $90.0 \pm 30.0$ & $0.0$ & 2/20 \\
$0.1/\sqrt{t}$ & $31.5 \pm 6.9$ & $94.6 \pm 21.7$ & $0.0$ & 1/20 \\
$0.2/\sqrt{t}$ & $41.6 \pm 14.1$ & $84.4 \pm 35.5$ & $0.0$ & 3/20 \\
\midrule
\textsc{Reliable-LCB}, $q = 1.00$ & $41.4 \pm 4.5$ & $\mathbf{100.0} \pm 0.0$ & $\mathbf{100.0}$ & \textbf{0/20} \\
\bottomrule
\end{tabular}
\end{table}

The decisive difference is not regret but whether an algorithm ends on the reliable path at all. \textsc{Reliable-LCB} plays $P^\star$ in every round of the final phase on all twenty instances, a hit rate of $100.0$ with zero spread, and nothing in the $\varepsilon$ grid matches it. The two families miss it for different reasons, in that a constant rate never commits, since a fraction $\varepsilon$ of its rounds goes to a random path by construction, which keeps its mean hit rate below one and adds a per-round cost that drives regret from $37.3$ to $295.7$ across the sweep. A decaying rate does commit, but on one to three of the twenty instances it commits to the wrong path and never recovers, which the table records as a minimum hit rate of zero beside a mean near $90$. The $4.1$ that \textsc{Reliable-LCB} gives up in mean regret to the cheapest constant rate, $\varepsilon = 0.01$, is well inside that schedule's own $\pm 9.5$ spread, and $\varepsilon = 0.01$ pays for it with a hit rate of $84.0\%$ and three lost runs.

The ranking at $T = 1000$ is not the whole story, since a constant rate makes regret linear in $T$ by construction, so Table~\ref{tab:longhorizon} extends four of the schedules to $T = 6000$. \textsc{Reliable-LCB} under the radius schedule $\beta_t = (t+1)^{-1}$ is flat once it commits, at a slope of $0.00000$ over the final thousand rounds, while every $\varepsilon$ schedule keeps accumulating, including the decaying one that looked best at $T = 1000$. The crossing round in the table is the round at which this reverses, that is the first round after which \textsc{Reliable-LCB} has the lower mean cumulative regret and keeps it for the rest of the horizon, so it marks where the radius schedule takes over from the $\varepsilon$ schedule as the better of the two. It is a round index rather than a regret value, and the two regret columns straddle it in every row.

\begin{table}[htbp!]
\centering
\caption{Extending the horizon to $T = 6000$, mean over the 20 instances. The crossing round is the first round after which \textsc{Reliable-LCB} holds the lower mean cumulative regret for the remainder of the horizon, so it locates where the radius schedule overtakes the $\varepsilon$ schedule, and for the two schedules that begin below \textsc{Reliable-LCB} it falls between the two regret columns. The last column is the mean regret accumulated per round over the final thousand rounds. The best value in each column is in bold.}
\label{tab:longhorizon}
\vspace{0.6em}
\small
\setlength{\tabcolsep}{5pt}
\begin{tabular}{lccccccc}
\toprule
& \multicolumn{2}{c}{Hit rate (\%)} & \multicolumn{2}{c}{$\Reg(T)/w^\star$} & Crossing & Slope \\
\cmidrule(lr){2-3} \cmidrule(lr){4-5}
Schedule & $T = 1000$ & $T = 6000$ & $T = 1000$ & $T = 6000$ & round & per round \\
\midrule
\textsc{Reliable-LCB}, $q = 1$ & $\mathbf{100.0}$ & $\mathbf{100.0}$ & $42.1$ & $\mathbf{42.1}$ & --- & $\mathbf{0.00000}$ \\
$\varepsilon = 0.01$ & $84.0$ & $88.8$ & $37.3$ & $118.3$ & $1279$ & $0.01802$ \\
$\varepsilon = 0.05$ & $90.1$ & $94.7$ & $93.1$ & $440.0$ & $272$ & $0.07173$ \\
$0.05/\sqrt{t}$ & $90.0$ & $90.0$ & $\mathbf{27.6}$ & $44.5$ & $5184$ & $0.00299$ \\
\bottomrule
\end{tabular}
\end{table}

The two families lose for different reasons. The constant rate accumulates at $0.07173$ per round at the horizon because it never stops sampling random paths, more than twenty times the decaying rate's $0.00299$. The decaying rate has all but stopped exploring, so most of what remains of its slope comes from the instances it has already lost, the two that Table~\ref{tab:eps-grid} counts as locked. Its failure is not wasted exploration but an irreversible decision, which is what optimism prevents.

We report the constant rate $\varepsilon = 0.05$ in Section~6 as a conventional default. It is not the setting most favorable to the baseline: $\varepsilon = 0.01$ reaches a lower regret and $\varepsilon = 0.10$ avoids lock-in altogether, while the decaying schedules beat it on regret at that horizon. The comparison in the main text therefore does not rest on a schedule chosen in our favor, and the alternatives are all reported above.

\subsection{Sensitivity to the Risk Aversion $\lambda$}
\label{app:lambda}

Here $\lambda$ is the only parameter that moves, and it is important that $\alpha$ does not. The two constants play distinct roles: $\alpha$ fixes the criterion $\CVaR_\alpha$ against which every path is scored, while $\lambda$ enters only the objective the algorithm optimizes. Proposition~4.1 ties them together at $\lambda = k(\alpha)$, and this subsection asks what the cost is when they come apart, which is a question only a fixed criterion can answer. We therefore hold $\alpha$ fixed and sweep $\lambda$ over a $40$-point geometric grid on $[0.05, 50]$, together with the two constants $k(\alpha) \approx 2.063$ and $c(\alpha) \approx 4.359$ evaluated exactly.

Those two constants delimit the range of $\lambda$ that Section~4.1 gives a meaning to. At $\lambda = k(\alpha)$ the M-SD objective is exactly $\CVaR_\alpha$ under Gaussian path costs, and at $\lambda = c(\alpha)$ it is the worst-case $\CVaR_\alpha$ over all distributions with the same first two moments. Sweeping between them therefore traverses the entire span from full trust in Gaussian tails to trust in nothing beyond the mean and the standard deviation.

\begin{figure}[htbp!]
\centering
\includegraphics[width=\textwidth]{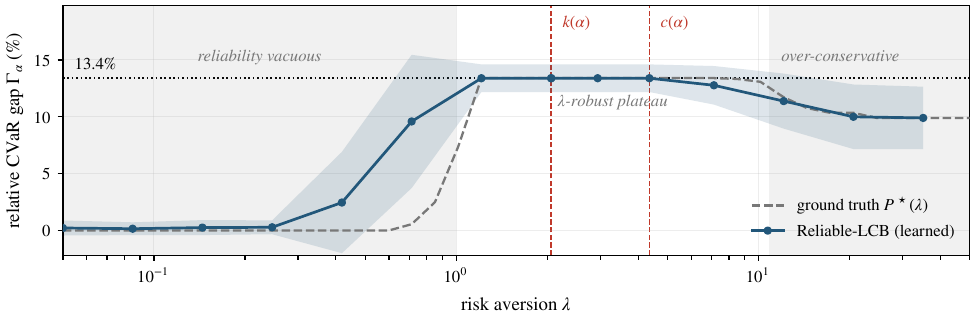}
\caption{Relative CVaR gap $\Gamma_\alpha$ against the risk aversion $\lambda$, at the fixed evaluation level $\alpha$, over the 20 instances. Both curves measure the gap against the same baseline, the exact mean optimum $P^{\mathrm{nom}}$, and differ only in the reliable path they compare it with. The dashed curve uses the exact M-SD optimum $P^\star(\lambda)$, and the marked curve uses the path on which \textsc{Reliable-LCB} settles. The band is one standard deviation of the converged curve across instances. The grey spans mark the two regimes outside the plateau, and the dotted rule is the plateau value.}
\label{fig:lambda}
\end{figure}

Figure~\ref{fig:lambda} plots the relative CVaR gap $\Gamma_\alpha$ of Equation~\eqref{eq:relcvargap} against $\lambda$ in both versions, with $P^\star$ now the M-SD optimum at the swept $\lambda$ rather than at $k(\alpha)$. The baseline is the exact mean optimum in both versions rather than a path learned by \textsc{Nominal-LCB}. That algorithm does not depend on $\lambda$, so rerunning it at every point of the sweep would add its own convergence failures to the curve without telling us anything about $\lambda$. The gap is not monotone, and three regimes separate along the sweep.

At small $\lambda$ the M-SD optimum sits at or very near the mean optimum, $\Gamma_\alpha$ is zero or nearly so, and reliable routing has little to offer. This is the degenerate case that Definition~4.5 excludes by requiring a detour to exist. Instances leave this regime at different $\lambda$ rather than together, so the averaged curve climbs gradually towards the plateau instead of stepping up.

From $\lambda \approx 1$ the M-SD optimum stops moving and $\Gamma_\alpha$ holds its maximum of $13.4 \pm 1.2\%$, the value the $K = 15$ row of Table~\ref{tab:ksweep} also reports, with the two curves lying on top of one another. A direct check over the grid confirms that the M-SD optimum is the exact $\CVaR_\alpha$-optimal path on all 20 instances for $\lambda$ between $1.2$ and $7.8$, an interval that still contains $[k(\alpha), c(\alpha)]$, so the surrogate of Proposition~4.1 is exact here at the level of the selected path and not merely of the objective.

Instances leave that range at different points rather than together, the first at $\lambda \approx 8$ and the median at about $11$, where the shading resumes. The optimum begins refusing low-variance risky edges that were worth taking, each refusal shedding a little variance at the price of more mean, the reliable path drifts away from the $\CVaR_\alpha$-optimal one, and the averaged gap falls back to about $9.9\%$.

The three regimes indicate that $\lambda$ admits an interior optimum rather than a monotone trade-off. Below the separation band the reliable and nominal optima coincide and risk-aware routing yields no benefit. Above the plateau the objective overweights the standard deviation and declines variance reductions whose mean cost exceeds their value, and the attained benefit deteriorates from $13.4\%$ to $9.9\%$. Increasing risk aversion beyond the plateau therefore reduces the realized $\CVaR_\alpha$ improvement rather than enlarging it. The plateau is nevertheless wide and its location is determined a priori, since it contains the interval $[k(\alpha), c(\alpha)]$ of Section~4.1 on every instance. Any $\lambda$ between the Gaussian-matching and distribution-free values therefore attains the maximal gap without instance-specific tuning.

\subsection{Robustness to the Density of Risk Cells}
\label{app:ksweep}

Here $K$ is the only parameter that moves, so the $K = 15$ row reproduces the setting of Section~6. We vary the number of risk cells $K \in \{10, 15, 20\}$, rather than the grid side $N$, because the reliability trade-off is governed by how many risk cells the optimal path must negotiate: enlarging $N$ at fixed $K$ only dilutes that density, qualitatively like reducing $K$, whereas $N$ by itself merely rescales the path length and edge count that the regret bounds already track.

Table~\ref{tab:ksweep} reports both gaps at each density, and neither trends with $K$. The reliability an instance offers is unchanged as risk cells are added, even though the number of them that end up on the corridor grows by half across the range, so the benefit reported at $K = 15$ in the main text is not an artifact of that choice.

\begin{table}[htbp!]
\centering
\caption{Robustness to the number of risk cells $K$. Active $K$ is the mean number of active risk cells. $\Gamma / w^\star$ is the normalized M-SD reliability gap and $\Gamma_\alpha$ the relative CVaR gap, each evaluated both at the two exact optima and at the paths the two algorithms converge to. Entries are means $\pm$ one standard deviation over the 20 draws.}
\label{tab:ksweep}
\vspace{0.6em}
\small
\setlength{\tabcolsep}{4.5pt}
\begin{tabular}{lccccccc}
\toprule
& & \multicolumn{2}{c}{Ground truth} & \multicolumn{2}{c}{At convergence} & \multicolumn{2}{c}{Hit rate (\%)} \\
\cmidrule(lr){3-4} \cmidrule(lr){5-6} \cmidrule(lr){7-8}
$K$ & Active $K$ & $\Gamma / w^\star$ (\%) & $\Gamma_\alpha$ (\%) & $\Gamma / w^\star$ (\%) & $\Gamma_\alpha$ (\%) & Reliable & Nominal \\
\midrule
$10$ & $4.2$ & $6.7 \pm 1.5$ & $13.7 \pm 0.8$ & $5.5 \pm 2.1$ & $12.1 \pm 4.1$ & $100.0$ & $50.0$ \\
$15$ & $4.6$ & $6.4 \pm 1.6$ & $13.4 \pm 1.2$ & $5.6 \pm 2.0$ & $12.8 \pm 3.2$ & $100.0$ & $30.0$ \\
$20$ & $6.0$ & $6.9 \pm 1.6$ & $13.7 \pm 1.6$ & $6.2 \pm 1.8$ & $13.0 \pm 3.2$ & $99.9$ & $50.0$ \\
\bottomrule
\end{tabular}
\end{table}

The two algorithms separate the same way at every density. \textsc{Reliable-LCB} reaches its own optimum and stays on it through the final phase whatever the value of $K$, whereas \textsc{Nominal-LCB} reaches its own optimum on a minority of instances and freezes elsewhere. Its target is the harder one to resolve, since the edge means are close to uniform across the grid and separate the mean optimum from its competitors by very little.

\clearpage
\section{Expected Regret under Constant and Polynomially Decaying Radius Schedules}
\label{app:shrinking-radii}

The base confidence radii in \textup{(9)} decrease as an edge accumulates
observations, even under the default radius schedule $\beta_t\equiv1$. Here we
study the additional effect of multiplying both radii by $\beta_t$. Scaling the
radii below their base values can invalidate the optimism argument in
Appendix~\ref{app:regret-proofs}.
With a positive gap, we need optimism on rarely observed edges only until
every edge of $P^\star$ has enough samples for an accurate estimate.

Fix an instance with $\Delta_{\min}=\min_{P\ne P^\star}(w(P)-w^\star)>0$
and fix $\delta\in(0,1)$. For each horizon $T$, run
Algorithm~1 with $\iota=\ln(4mT/\delta)$, an exact oracle,
and both radii in \textup{(9)} multiplied by $\beta_t$. The results also
apply to \textsc{Correlated-Reliable-LCB} with the true correlation matrix
under Assumption~\ref{asm:nonneg}, scaling both radii in the same way.
Constants may depend on the instance, $\delta$, and the schedule, but are
independent of $T$.

\begin{theorem}[Constant radius schedule]
\label{thm:fixed-shrinkage}
If $\beta_t\equiv b$ for a fixed $b\in(0,1)$, then
\begin{equation}
  \E[\Reg(T)]
  =\mathcal{O}\!\left(\log T+T^{1-b^2}\log T\right)=o(T).
  \label{eq:fixed-shrinkage}
\end{equation}
\end{theorem}
For $b=1/2$ this gives $\mathcal{O}(T^{3/4}\log T)$, which need not be sharp.

\begin{theorem}[Polynomially decaying radius schedule]
\label{thm:polynomial-decay}
If $\beta_t=(t+1)^{-q}$ for a fixed $q>0$, put $a=1/(2q+1)$.
There exist constants $C,c>0$ such that, for all sufficiently large $T$,
\begin{equation}
  \E[\Reg(T)]\leq C(\log T)^a+CT\exp\!\left[-c(\log T)^a\right]=o(T).
  \label{eq:polynomial-decay}
\end{equation}
\end{theorem}
In particular, the experimental choice $q=1$ in Table~\ref{tab:params} gives
\begin{equation}
  \E[\Reg(T)]
  =\mathcal{O}\!\left((\log T)^{1/3}+T e^{-c(\log T)^{1/3}}\right).
  \label{eq:polynomial-decay-one}
\end{equation}
The second term in this bound is $T^{1-c/(\log T)^{2/3}}$. It is sublinear
but grows faster than $T^r$ for every fixed $r<1$, including $r=1/2$.

\begin{proof}[Proof of Theorems~\ref{thm:fixed-shrinkage} and~\ref{thm:polynomial-decay}]
Let $\Delta_{\max}$ denote the largest path gap. Set $D=L(1+\lambda)$
and $\varepsilon=\Delta_{\min}/(4D)$. For an integer $n\geq2$, let
$h=mn+1$ and $\gamma=\beta_h$. We will choose $n$ so that
\begin{equation}
  h\leq T,\qquad \beta_{n-1}r_\sigma(n)\leq\varepsilon.
  \label{eq:shrink-threshold}
\end{equation}
Call an edge well sampled if its count before the round is at least $n$.
Whenever the chosen path contains an edge with fewer than $n$ samples,
charge the round to one such edge. Its count increases by one, so each edge
receives at most $n$ charges. At most $mn$ rounds are charged. Thus by round
$h$ the algorithm must play a path whose edges are all well sampled.

\paragraph{Two accuracy requirements.}
Let $\mathcal G$ be the event that, for every edge $e$ and
$x\in\{\mu,\sigma\}$, the estimates satisfy
\begin{equation*}
  |\hat x_{e,k}-x_e|\leq
  \begin{cases}
    \gamma r_x(k),&1\leq k<n,\\
    \varepsilon,&n\leq k\leq T,
  \end{cases}
\end{equation*}
where the standard deviation condition starts at $k=2$.
For each edge, extend its observation sequence after the horizon with
independent draws from its marginal law. Since each path is chosen before
observing the current costs, the resulting sequence for that edge is i.i.d.
This lets us use fixed-sample bounds without conditioning on the count reached.

For $k<n$, the inequalities in the proof of Lemma~\ref{lem:concentration}
give failure probability at most $2e^{-\gamma^2\iota}$ per estimate.
For $k\geq n$, each tail is at most $2e^{-(k-1)\varepsilon^2/2}$.
A union bound over edges and counts, summing the latter tails as a geometric series, gives
\begin{equation}
  \Prob(\mathcal G^c)
  \leq 4mn e^{-\gamma^2\iota}
      +\frac{4m e^{-(n-1)\varepsilon^2/2}}{1-e^{-\varepsilon^2/2}} .
  \label{eq:shrink-failure}
\end{equation}

\paragraph{Comparison with the optimal path.}
Work on $\mathcal G$ and write $\underline w_t(P)$ for the score minimized
by the oracle. Through round $h$, $\beta_t\geq\gamma$, so each lower
estimate on an edge with fewer than $n$ samples is at most its true parameter.
This includes the zero estimates at count zero and the zero standard deviation
at count one. At any round $t$ with $k=T_{e,t-1}\geq n$, we have $t>k$
and $r_\mu(k)\leq r_\sigma(k)\leq r_\sigma(n)$. By monotonicity of the
schedule and \eqref{eq:shrink-threshold}, both bonuses are at most
$\varepsilon$. Each truncated estimate therefore lies between
$x_e-2\varepsilon$ and $x_e+\varepsilon$.

The path objective is coordinatewise nondecreasing on nonnegative inputs.
By Lemma~\ref{lem:seminorm}, changing each edge parameter by at most $u$
changes the objective by at most $Lu+\lambda Lu=Du$ (take $R=I$ for
independent costs). Hence
\begin{align*}
  \underline w_t(P^\star)&\leq w^\star+D\varepsilon
      &&\text{for }t\leq h,\\
  \underline w_t(P)&\geq w(P)-2D\varepsilon
      &&\text{whenever all edges of }P\text{ are well sampled.}
\end{align*}
Since $3D\varepsilon<\Delta_{\min}$, a suboptimal path with all edges well
sampled cannot minimize the score through round $h$. The entirely well-sampled
path played by then must therefore be $P^\star$. Its edge counts never decrease,
so the upper bound on $\underline w_t(P^\star)$ continues to hold after $h$.
Every suboptimal play is consequently among the at most $mn$ charged rounds.
Using $\Reg(T)\leq T\Delta_{\max}$ on $\mathcal G^c$ gives
\begin{equation}
  \E[\Reg(T)]\leq \Delta_{\max}\bigl(mn+T\Prob(\mathcal G^c)\bigr).
  \label{eq:shrink-count}
\end{equation}

\paragraph{Constant radius schedule.}
Take $n=1+\lceil 2b^2\iota/\varepsilon^2\rceil$. Then
$br_\sigma(n)\leq\varepsilon$ and $h=\mathcal O(\log T)$, so
\eqref{eq:shrink-threshold} holds for large $T$. Since $\gamma=b$ and
$(n-1)\varepsilon^2/2\geq b^2\iota$, \eqref{eq:shrink-failure} gives
$\Prob(\mathcal G^c)=\mathcal O(n e^{-b^2\iota})
=\mathcal O(T^{-b^2}\log T)$. Equation~\eqref{eq:shrink-count} now gives
\eqref{eq:fixed-shrinkage}, which is sublinear since $b^2>0$.

\paragraph{Polynomially decaying radius schedule.}
Take $n=1+\lceil(2\iota/\varepsilon^2)^a\rceil$. Then
\[
  \beta_{n-1}r_\sigma(n)
  \leq \sqrt{\frac{2\iota}{(n-1)^{2q+1}}}\leq\varepsilon,
  \qquad
  \gamma^2\iota=\frac{\iota}{(mn+2)^{2q}}
  =\Theta(\iota^{1-2qa})=\Theta(\iota^a).
\]
Here $n-1=\Theta(\iota^a)$, so $h\leq T$ for large $T$.
Absorbing the factor $n$ in \eqref{eq:shrink-failure} by decreasing the
positive constant in the exponent yields
$\Prob(\mathcal G^c)\leq C e^{-c(\log T)^a}$.
Substitution into \eqref{eq:shrink-count} proves \eqref{eq:polynomial-decay},
since $a>0$ and both terms divided by $T$ tend to zero.
\end{proof}

\paragraph{Updating only observed edges.}
The experimental implementation retains an edge's lower estimates between
observations. If its last observation was in round $s$ (counting from one),
the stored estimates use the multiplier $s^{-q}$. For an edge with $k\geq1$
observations before round $t$, we have $k\leq s<t$. Thus $s^{-q}\geq\gamma$
through round $h$, and $s^{-q}\leq n^{-q}=\beta_{n-1}$ whenever $k\geq n$.
These are the only two bounds on the multiplier used in the proof, so
Theorem~\ref{thm:polynomial-decay} covers this update rule as well.

\par
\clearpage
\bibliographystyle{aaai2027}
\bibliography{references}